\PassOptionsToPackage{hyphens}{url}
\documentclass[]{tencentads_report}
\editorialfalse
\usepackage{tikz}
\usepackage{tabularx,amsmath,amssymb,makecell,multirow,needspace,float,flafter}
\newcolumntype{Y}{>{\raggedright\arraybackslash}X}
\newcolumntype{P}[1]{>{\raggedright\arraybackslash}p{#1}}
\DeclareRobustCommand{\code}[1]{{\ttfamily\detokenize{#1}}}
\hypersetup{pdfauthor={Tianyu Chang, Shiyu Tian, Tong Guo, Xinru Zhang, Peng Shi, Yafeng Ma, Jiajin He, Qinglin Lu},bookmarksnumbered=true,bookmarksdepth=3,
 pdfsubject={technical report}}
\newcommand{\val}[1][1.7em]{\rule[-0.45ex]{#1}{0.35pt}}
\newcommand{\res}[1]{\val{}}

\newcommand{\setplatecaption}[2]{\expandafter\def\csname figtext#1\endcsname{#2}}
\setplatecaption{1}{Formats rise from message (text, image) to timeline (video), feed (short video) and system (playable). Playable ads draw $8\times$ and $16\times$ the installs per impression of non-playable formats (top-spending game advertisers and others). Tile Club and Soccer Stars are game demo ads, Starbucks and foodpanda product interactive ads.}
\setplatecaption{3}{Five numbered stages turn one request into a game demo ad. Input understanding reads text, a URL link, video or HTML into the gameplay and six creative dimensions; creative planning fixes the interaction form and a code skeleton; asset generation produces and checks the six asset classes and forms the first build; iterative quality assurance checks gameplay alignment, asset quality and format compliance and returns each failed check to its owner for repair and retest; platform adaptation repackages the accepted HTML file for a specific delivery platform. The final box shows the delivered ad: one HTML file.}
\setplatecaption{4}{The two routes to a creative, from scratch (top) and derivation (bottom). Input understanding turns text, video, URL link or HTML into the same gameplay record and six creative dimensions. From scratch reproduces the gameplay with all six dimensions designed; derivation keeps the gameplay and changes four dimensions (orange) while two stay (indigo), driven here by a fruit$\rightarrow$candy request. Both routes end in a single playable HTML file.}
\setplatecaption{5}{Iterative quality assurance checks one derived Tile Club build ($0.39$\,MiB) on gameplay, assets and format: gameplay and format pass, while assets fail on two blank cells. The failed check returns to asset generation, which redraws the missing tiles and re-tests all three checks; when all pass the creative ships as one HTML game demo ad.}
\setplatecaption{8}{Ablation: what each stage leaves when removed whole. Each card pairs, for one test item per stage family, the delivered full-chain build (left) with the output of the variant that removes that stage (right), both recorded under the same input; red marks the defect and the tag says whether the build ships.}
\setplatecaption{9}{From-scratch route: two runs from input (left) to delivered game demo ad (right)---a Tile Club tower rebuilt from a gameplay video and Number Tiles built from a text brief alone. Recorded clips play the input video and each delivered build.}
\setplatecaption{10}{Derivation route: two runs from a delivered game demo ad (left, recorded original) to the build derived from it (right). Head Ball 2 moves its pitch to a rooftop futsal court with the same controls and two players; Crossword Master keeps its board and tutorial word as a wooden letterpress tray on newsprint.}
\setplatecaption{11}{}
\setplatecaption{12}{Product interactive route: two runs from supplied assets (left) to delivered file (right)---a wheel built from one product image and one price line, and a claw from a brand visual and four product elements. The delivered frame plays that file.}

\newcolumntype{Q}[1]{>{\raggedleft\arraybackslash}p{#1}}
\newcommand{\panelname}[1]{\par\addvspace{5pt}\noindent\textbf{#1}\par\nobreak\vspace{2pt}\noindent\ignorespaces}

\newcommand{\rh}[1]{\textbf{\shortstack[r]{#1}}}

\newcommand{\platefraction}[1]{%
  \ifcase#1 1\or.92\or.92\or.905\or.92\or.92\or.91\or.94\or.94\or.92\or.94\or.91\or.90\or.90\fi}
\newlength{\platewidth}
\newcommand{\plateplain}[2][t]{%
  \begin{figure}[#1]
  \centering
  \begin{minipage}{\linewidth}
    \centering
    \includegraphics[width=\platewidth]{figures/#2.pdf}\par
    \if\relax\detokenize\expandafter{\csname figtext#2\endcsname}\relax
      \refstepcounter{figure}\label{fig:#2}%
    \else
      \captionsetup{skip=4pt,justification=raggedright,singlelinecheck=false}
      \caption{\csname figtext#2\endcsname}\label{fig:#2}%
    \fi
  \end{minipage}
  \end{figure}}
\newcommand{\plate}[1]{%
  \setlength{\platewidth}{\linewidth}%
  \ifnum#1=13 \plateplain[t]{#1}\else\ifnum#1=8 \setlength{\platewidth}{0.74\linewidth}\plateplain[!htbp]{#1}\else\ifnum#1=10 \setlength{\platewidth}{0.84\linewidth}\plateplain[!htbp]{#1}\else\ifnum#1=12 \setlength{\platewidth}{0.84\linewidth}\plateplain[!htbp]{#1}\else\ifnum#1=9 \setlength{\platewidth}{0.84\linewidth}\plateplain[!htbp]{#1}\else\ifnum#1=1 \setlength{\platewidth}{0.93\linewidth}\plateplain[t]{#1}\else\plateplain[!htbp]{#1}\fi\fi\fi\fi\fi\fi}
\newcommand{\platehere}[2][\linewidth]{%
  \par\addvspace{6pt plus 2pt minus 2pt}%
  \noindent\begin{minipage}{\linewidth}
  \centering
  \includegraphics[width=#1]{figures/#2.pdf}\par
  \captionsetup{skip=4pt,justification=raggedright,singlelinecheck=false}%
  \captionof{figure}{\csname figtext#2\endcsname}\label{fig:#2}
  \end{minipage}\par\addvspace{4pt plus 1pt minus 1pt}}
\newcommand{\tabcompact}{1.15}
\newcommand{\tabstart}[2]{\begin{table}[!htbp]\centering\begin{minipage}{\linewidth}
\captionof{table}{#2}\label{tab:#1}\small\setlength{\tabcolsep}{3.2pt}\renewcommand{\arraystretch}{\tabcompact}}

\newcommand{\tabend}{\end{minipage}\end{table}}

\newcommand{\stagehead}[2]{\par\Needspace{6\baselineskip}\subsection{#1}%
\if\relax\detokenize{#2}\relax\else{\setlength{\parskip}{2.2pt}#2\par}\vspace{1.5pt}\fi}

\titlespacing*{\subsubsection}{0pt}{1.15ex plus .35ex minus .2ex}{0.45ex plus .15ex}
\newcommand{\tbl}[1]{\ifnum\pdfstrcmp{\detokenize{#1}}{3}=0\par\input{tables/#1.tex}\par\else\par\addvspace{6pt plus 2pt minus 2pt}\input{tables/#1.tex}\par\addvspace{4pt plus 1pt minus 1pt}\fi}

\hypersetup{pdftitle={AdMuse Playable: An Agent for Automated Interactive Ad Production}}
\definecolor{coverRose}{HTML}{FFF1EF}
\definecolor{coverIris}{HTML}{F0EDFF}
\definecolor{coverInk}{HTML}{1C1524}
\definecolor{coverMeta}{HTML}{393442}
\definecolor{coverRule}{HTML}{D7D6D9}
\definecolor{coverCoral}{HTML}{F78C76}
\definecolor{coverOrchid}{HTML}{CD7BAF}
\definecolor{coverBlue}{HTML}{797AE2}
\definecolor{coverSep}{HTML}{B9AAD3}
\definecolor{coverPurple}{HTML}{64427D}
\definecolor{coverLink}{HTML}{514B57}
\definecolor{coverTitle}{HTML}{14141C}
\newcommand{\corricon}{\tikz[baseline=-1pt]{\draw[coverPurple,line width=0.4pt,line join=round] (0,0) rectangle (7pt,5pt); \draw[coverPurple,line width=0.35pt,line join=round] (0.2pt,5pt)--(3.5pt,2.1pt)--(6.8pt,5pt);}}
\newcommand{\corrmark}{\,\raisebox{0.55ex}{\corricon}}
\newcommand{\coverdate}{December 2026}

\makeatletter
\fancypagestyle{playablefirst}{%
  \fancyhf{}%
  \fancyfoot[C]{\small\sffamily\thepage}%
}
\renewcommand{\maketitle}{%
  \thispagestyle{playablefirst}%
  \begingroup
  \setlength{\parskip}{0pt}%
  \vspace*{-61pt}%
  \begin{tcolorbox}[enhanced,arc=3.5mm,frame hidden,boxrule=0pt,
      before skip=0pt,after skip=0pt,boxsep=0pt,
      height=170pt,valign=top,left=12pt,right=12pt,top=19.0pt,bottom=0pt,
      interior style={left color=coverRose,right color=coverIris},
      overlay={%
        \begin{tcbclipinterior}
          \foreach \r in {60,69,78}{
            \draw[coverCoral!26!coverRose,line width=.57pt]
              ([xshift=-10pt,yshift=-20pt]frame.south west) circle[radius=\r pt];
            \draw[coverBlue!19!coverIris,line width=.57pt]
              ([xshift=15pt,yshift=18pt]frame.north east) circle[radius=\r pt];
          }
          \shade[left color=coverCoral,middle color=coverOrchid,right color=coverBlue]
            (frame.north west) rectangle ([yshift=-2.9pt]frame.north east);
        \end{tcbclipinterior}
      }]
    \centering\sffamily
    {\bfseries\fontsize{28.83}{34}\selectfont\color{coverInk}%
      \raisebox{0pt}[25.5pt][10.2pt]{%
        \raisebox{-10.53pt}{\includegraphics[width=159.2pt]{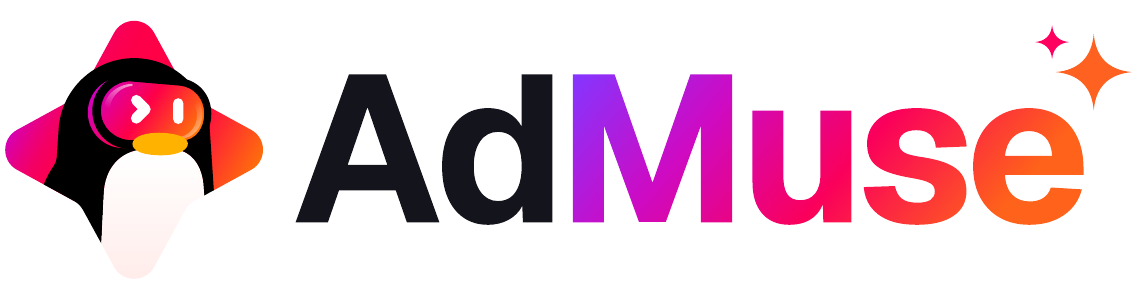}}%
        \hspace{2.9pt}{\color{coverTitle}Playable}}\par}
    \vspace{3.35pt}
    {\bfseries\fontsize{12.46}{15}\selectfont\color{coverInk}\playablesubtitle\par}
    \vspace{12.1pt}
    {\normalfont\fontsize{10.3}{12.5}\selectfont\color{coverInk}\@author\par}
    \vspace{4.5pt}
    {\normalfont\fontsize{8.6}{10.6}\selectfont\color{coverMeta}\@reportaffil\par}
    \vspace{2.4pt}
    {\color{coverRule}\rule{332.2pt}{0.5pt}\par}
    \vspace{5.0pt}
    \makebox[\linewidth][s]{\hspace*{18.8pt}%
      \raisebox{-12.6pt}{\includegraphics[height=29.7pt]{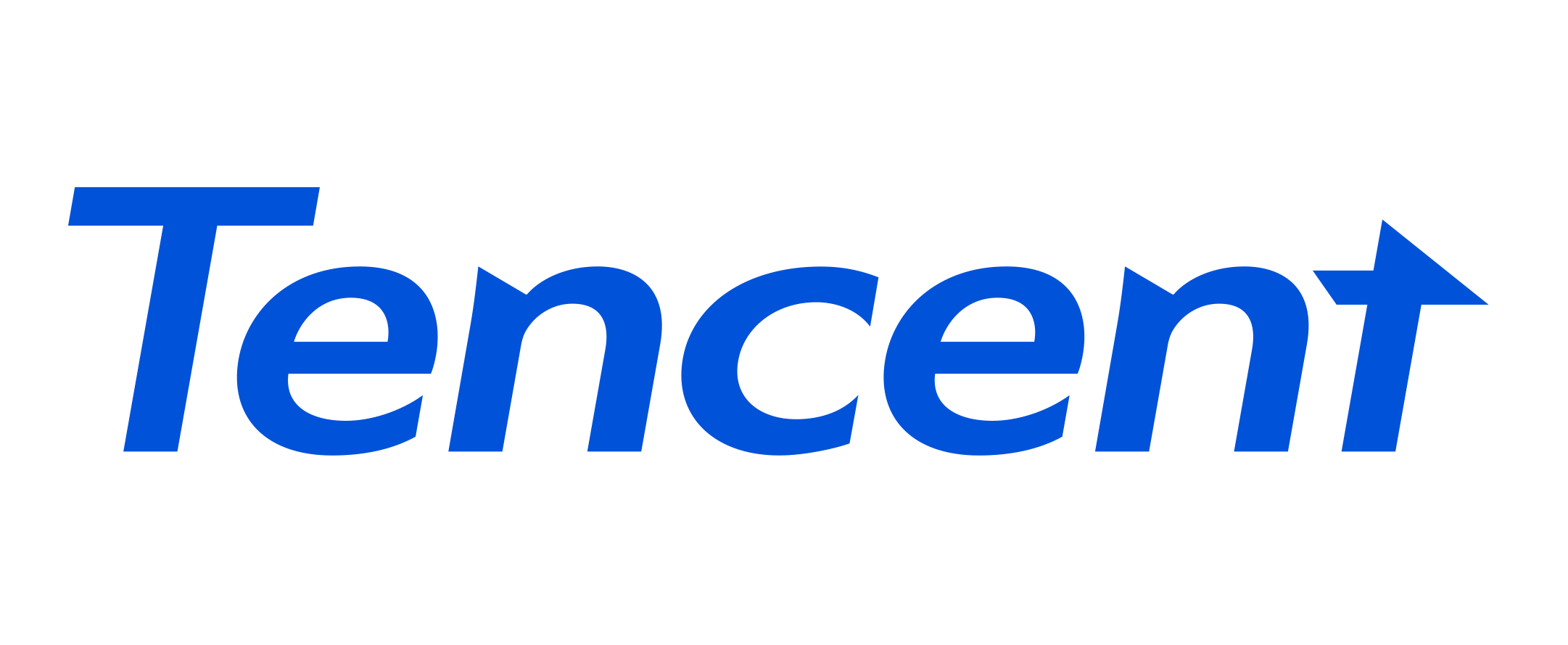}}%
      \hfill{\fontsize{9.01}{10.8}\selectfont\color{coverLink}\hypersetup{linkcolor=coverLink,urlcolor=coverLink}%
        \raisebox{-1.1pt}{\includegraphics[height=8.5pt]{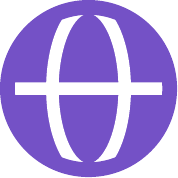}}\hspace{3.1pt}%
        \href{https://tencent.github.io/Admuse/}{Website}\hspace{13pt}%
        \raisebox{-1.1pt}{\includegraphics[height=8.5pt]{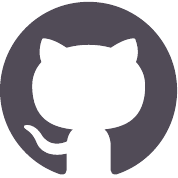}}\hspace{2.7pt}%
        \href{https://github.com/Tencent/Admuse}{GitHub}\hspace{11pt}%
        \raisebox{-1.1pt}{\includegraphics[height=8.5pt]{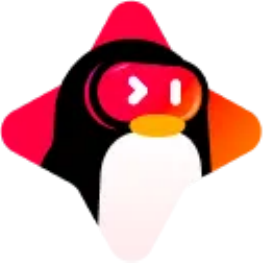}}\hspace{2.5pt}%
        \href{https://admuse.qq.com/}{AdMuse}}\hfill
      \raisebox{-13.9pt}{\includegraphics[height=32.4pt]{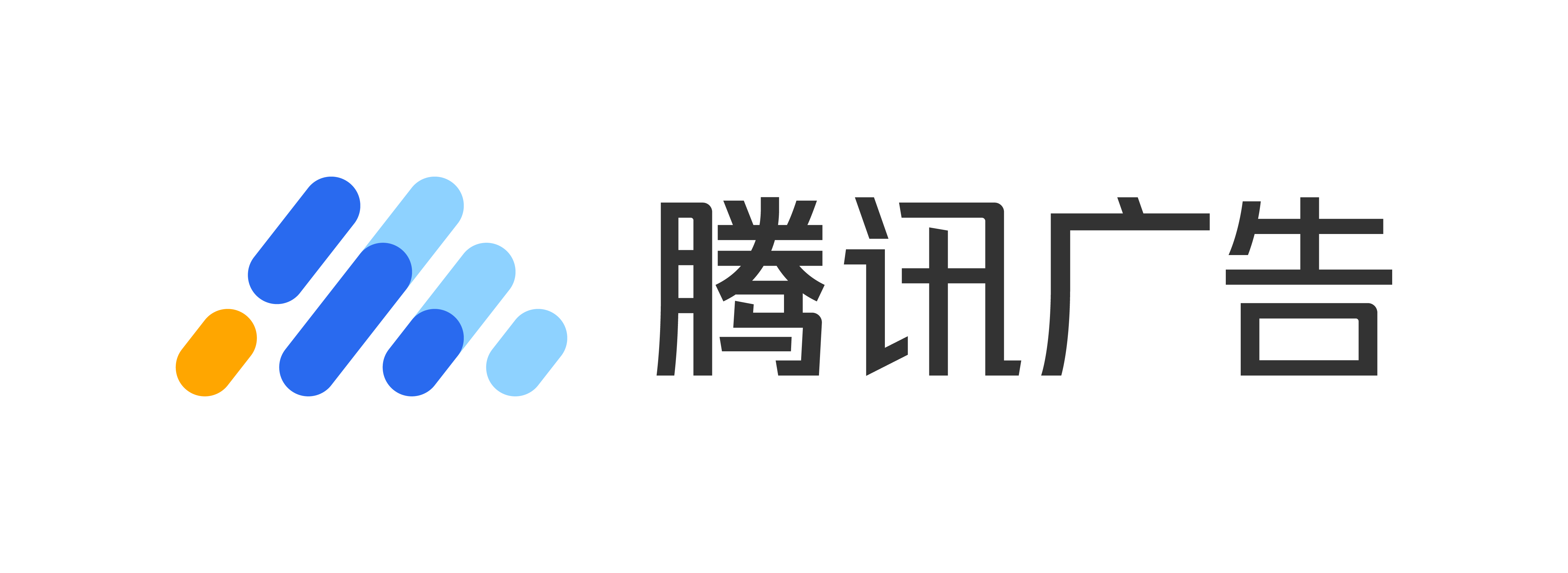}}\hspace*{10.6pt}}
  \end{tcolorbox}
  \vspace{11.4pt}
  \begin{tcolorbox}[enhanced,colback=white,colframe=tcblue!72,
      boxrule=.65pt,arc=2mm,boxsep=0pt,left=3mm,right=3mm,
      top=2mm,bottom=2mm,before skip=0pt,after skip=0pt]
    {\normalfont\small\color{tcgrey}%
      \textbf{\textcolor{tcblue}{Abstract}}\enspace\@reportabstract\par}
  \end{tcolorbox}
  \endgroup
  \vspace{4mm}
}
\makeatother

\title{AdMuse Playable}
\newcommand{\playablesubtitle}{An Agent for Automated Interactive Ad Production}
\author{Tianyu Chang, Shiyu Tian, Tong Guo, Xinru Zhang, Peng Shi, Yafeng Ma, Jiajin He\corrmark, Qinglin Lu\corrmark}
\affiliation{Playable Agent, Tencent Ads (AMS), Tencent Inc. \textcolor{coverSep}{|}\,\raisebox{0.15ex}{\corricon}\, Corresponding authors\ \textcolor{coverSep}{|}\ \coverdate}
\abstract{
Interactive ads turn passive viewing into participation. Game demo ads let users try core gameplay, and product interactive ads reveal a product benefit through a short interaction. Producing a high-quality interactive ad still depends on manual work and typically requires a significant investment of time and money.
To address these problems, we present AdMuse Playable, an end-to-end agent that turns text, a video, a URL link or an existing playable ad (HTML) into a deliverable interactive ad through five stages: input understanding reads each accepted input and records the gameplay or selling points and the six creative dimensions with evidence; creative planning fixes the interaction form, gameplay or interaction flow and a code skeleton; asset generation produces and checks the six asset classes and fills the passing assets into the code skeleton to form a first build; iterative quality assurance checks gameplay alignment, asset quality and format compliance and returns each failed check to the stage that owns it for repair and retest; and platform adaptation repackages the accepted HTML file for a specific delivery platform.
With the agent, a producer creates high-quality game demo ads and product interactive ads at lower cost and in less time than manual production. On 40 test items selected from the platform's real production and live delivery records, AdMuse Playable returned a usable creative in one pass for 85.0\,\% and 77.5\,\% of them with GPT-6.1-Sol and DeepSeek-V4.1-Flash, against 60.0\,\% and 45.0\,\% for general agents and 32.5\,\% for manual production. Time per creative fell from 370 min to 16--42 min and cost per usable creative from USD~264.62 to USD~5.81--6.59. Across eight live ad accounts over seven days, AdMuse Playable creatives drew 24.4\,\% of clicks from 12.1\,\% of impressions, with a CTR of 67.6\,\% against 28.9\,\% for other playable ads.}
\begin{document}
\setlength{\footskip}{23pt}
\pdfbookmark[1]{Abstract}{cover}
\maketitle
\section{Introduction}\label{sec:1}
\plate{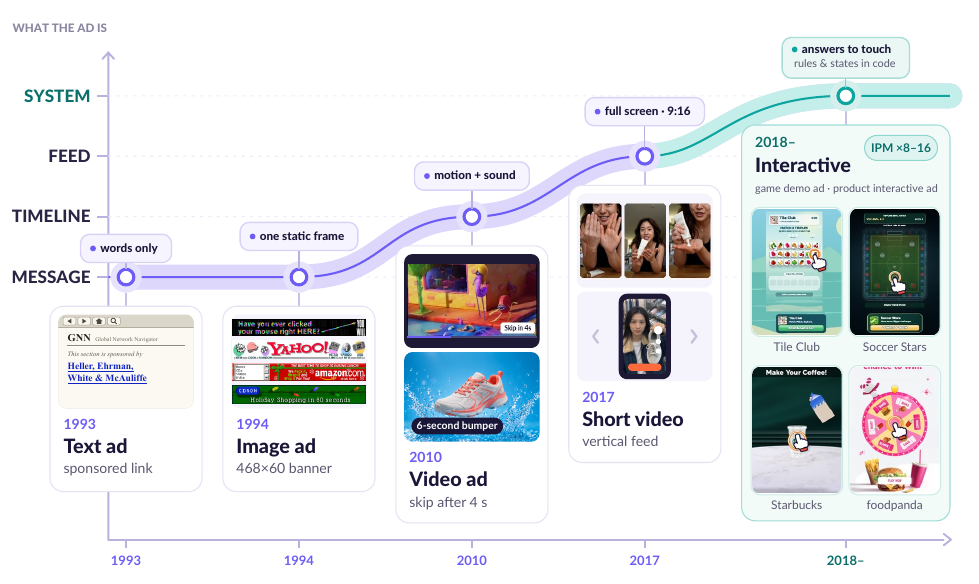}
\par\phantomsection\label{b:1-P1}
As shown in Figure~\ref{fig:1}, advertising formats have evolved from text to images, then to video and most recently to interactive playable ads. With each upgrade, advertisers can convey more information and use more diverse creative expressions to capture users' attention. However, in these traditional formats, users remain passive audiences who are forced to accept information, which leads to attention overload~\cite{ha2008clutter} and ad fatigue~\cite{speck1997avoidance,cho2004avoid}. In contrast, interactive ads turn users into active participants and decision-makers~\cite{rodgers2000iam}. They choose what to preview based on their interests, which alleviates these problems.

Interactive ads take two forms: game demo ads~\cite{hu2021playable} and product interactive ads~\cite{iab2019playables}. Game demo ads distill a game’s core gameplay into a short playable demo, allowing users to try the game before installing it. Product interactive ads, on the other hand, present a product’s selling points or benefits through interactive formats, such as spinning wheels, unboxing, or prize draws. A recent report~\cite{liftoff2025index} indicates that playable ads have an impression-to-install rate 8 times that of non-playable formats for top-spending game advertisers and 16 times for other advertisers, while the share of interactive ad spend among top apps grew by 20\% year over year.

Although interactive ads offer advantages in user engagement and advertising effectiveness, producing a high-quality interactive ad typically requires a significant investment of time and money. As large language models continue to improve their capabilities in code and image generation~\cite{xiao2024interaction2code,chen2025caig,hu2025genplayads}, automated creation of interactive ads has become possible. Code can be generated and repaired, and visual assets can be produced from text and brand inputs. However, these capabilities remain separate components rather than a single end-to-end agent that delivers an interactive ad from one request.

Existing work addresses pieces of this pipeline, but not the pipeline itself. For code production, Design2Code evaluates whether front-end code generated from screenshots reproduces the reference layout and visual elements~\cite{si2025design2code}, and PlayCoder uses a testing agent to operate a graphical interface, inspect the states reached by a sequence of actions, and guide code repair~\cite{peng2026playcoder}. For asset production, MIMO generates banners from text requirements and a brand logo, then uses multi-agent review to refine their layout and visual design~\cite{wang2025mirror}. These methods are effective within their respective stages, but each assumes that the stage before it has already produced a usable input. An input parser, a creative planner, an asset generator, and a quality-assurance (QA) loop remain separate tools, and the handoff between them is still manual. Integrating them into a single end-to-end agent is therefore not an incremental extension but a distinct problem. The agent must decide what to preserve from the input, what a derivative may vary, which failures belong to which stage, and how a repaired creative is retested without restarting from scratch.

To address these issues, we propose AdMuse Playable, an agent that turns text, a video, a URL link or an existing playable ad (HTML) into a deliverable interactive ad through five stages: (1) input understanding reads each accepted input and records the gameplay or selling points and the six creative dimensions with evidence; (2) creative planning fixes the interaction form, gameplay or interaction flow and a code skeleton, either from scratch or by keeping the gameplay of an accepted ad and changing only the declared dimensions; (3) asset generation produces and checks the six asset classes and fills the passing assets into the code skeleton to form a first build; (4) iterative quality assurance checks gameplay alignment, asset quality and format compliance and returns each failed check to the stage that owns it for repair and retest; and (5) platform adaptation repackages the accepted HTML file for the target platform.

Our contributions are as follows:
\begin{itemize}
    \item We propose AdMuse Playable, an end-to-end agent that turns text, video, a URL link, or an existing playable HTML ad into a deliverable interactive ad for a target platform, with explicit creative plans, frozen core constraints, and stage-owned repair and retest loops.
    \item We show that AdMuse Playable covers both game demo ads and product interactive ads in two ways: from scratch, taking text, video or a link with no code supplied, understanding the gameplay first and then designing all six creative dimensions on its own to produce an interactive ad from 0 to 1; and by derivation, turning one accepted ad into one or more variants that are more creative and more attractive while keeping its gameplay frozen and redesigning only the declared dimensions.
    \item We evaluate AdMuse Playable on 40 test items selected from the platform's real production and live delivery records. It yields a usable creative for 85.0\,\% and 77.5\,\% of them against 60.0\,\% and 45.0\,\% for the general agents and 32.5\,\% for manual production, at 16--42 minutes per test item against 370 minutes, and draws 24.4\,\% of clicks from 14.8\,\% of the delivered creatives in the live accounts.
\end{itemize}

\par
\par\phantomsection\label{b:1-P5}Section~\ref{sec:2} reviews related work, Section~\ref{sec:3} presents the agent and its five stages from input understanding to platform adaptation, Section~\ref{sec:4} reports the experiments and the three routes, and Section~\ref{sec:5} concludes.
\par
\section{Related Work}\label{sec:2}
\Needspace{4\baselineskip}\subsection{Generating games}\label{b:2.1}
Large language models generate complete games. Unlike static content, a game is event-driven and stateful, so it is judged not only by its code or visuals but also by whether a user can complete a playthrough under its rules. PlayCoder pairs the generator with a testing agent that plays the game towards task goals and a multi-agent repair loop that revises the implementation~\cite{peng2026playcoder}. GameCraft-Bench has agents build complete games in the Godot engine and judges recorded playthroughs with a rubric-guided multimodal model~\cite{luo2026gamecraftbench}. AVR-Agent selects assets, generates candidate games from audio-visual recordings and refines them with an omni-modal critic~\cite{jolicoeur2025avragent}. V-GameGym rates code-generated games on playability and visual quality in a UI sandbox~\cite{zhang2025vgamegym}. These studies treat playability as a primary standard for generated games.

Generating a game also requires its assets: scenes, characters and props, as well as sound effects and music. Existing work generates these assets along several routes. Among generative methods, CrawLLM uses a large language model to produce game themes and narrative and then drives a text-to-image model to create style-consistent characters and textures~\cite{zammit2026crawllm}. Narrative-to-Scene extracts objects and their spatial relations from a story and retrieves tiles to compose 2D scenes~\cite{chen2025narrativescene}. AudioGen and MusicGen generate sound effects and music clips from text~\cite{kreuk2023audiogen,copet2023musicgen}. For procedural content generation, learning level and asset distributions from existing game data forms a class of methods (PCGML)~\cite{summerville2018pcgml}, and the five-dollar model generates tile maps and pixel sprites from a sentence with a small text-to-image model~\cite{merino2023fivedollar}. Some assets can also be drawn directly by code. StarVector, for example, generates SVG code from an image~\cite{jain2025starvector}. These routes trade off quality, style consistency and cost. Diffusion models produce more polished visuals at higher cost, whereas procedural and code-drawn assets are editable, small and cheap but require carefully designed rules to guarantee quality.

These studies show that large language models can generate playable games and usable assets, but each addresses only one link in the chain. To produce an interactive ad automatically, four things are still needed at once: accurately understanding the gameplay to be reproduced from the input, choosing for each asset class a plan that is both attractive and fitting, checking gameplay, assets and delivery format together, and organising these steps into an executable process. This is the problem AdMuse Playable addresses.
\par
\Needspace{4\baselineskip}\subsection{Advertising and interactive creatives}\label{b:2.2}
Ad creatives have moved from still images through short video to interactive forms. For still images, CAIG generates product advertising images with a multimodal language model, adding e-commerce pre-training, a click-behaviour reward model and product-centric preference optimisation~\cite{chen2025caig}. For short video, VC-LLM encodes raw footage at high spatial and low temporal resolution and generates the script and edit decisions in one model~\cite{qian2025vcllm}, while Text-to-Edit steers editing through textual instructions~\cite{cheng2025texttoedit}. These outputs, however, are still images or linear clips that are identical for every viewer, and the user can only receive them passively.

An interactive ad differs from both. The user does not merely watch it but operates the ad, learning about the product and seeing feedback through that operation. It is also an ad, so it has to meet the delivery requirements of its target platform, and within those requirements stay as playable and attractive as possible. How such a format engages users is well studied. A survey of 342 Gen Z respondents applies the theories of reasoned action, uses and gratifications and planned behaviour to how playable ads shape download intention~\cite{hoang2024playable}. Hashem et al.\ surveyed 421 respondents and found that interactivity in playable ads raises engagement and strengthens brand recall and conversion~\cite{hashem2026playableads}. Oc et al., from 250 online delivery experiments with 268,209 consumers, found that gamified ads with a play objective significantly increase brand choice~\cite{oc2025touchswipe}.

These studies explain why users engage with interactive ads. Producing one, however, requires fixing the interaction form first, then generating assets, and carrying the same creative and its core gameplay through packaging, quality assurance and delivery. AdMuse Playable is designed along these lines.
\par
\Needspace{4\baselineskip}\subsection{LLM agents}\label{b:2.3}
Large language models are used not only for single-step generation but also as agents that alternate between reasoning and action. ReAct has a model alternate reasoning traces with actions and observations, so that environmental feedback guides the next step~\cite{yao2023react}. CodeAct makes executable code the action space, letting a model write and run programs to call tools and inspect results~\cite{wang2024codeact}. ChatDev organises several language-model agents as a software company, assigns roles such as programmer, reviewer and tester, and passes their conversation through design, coding, testing and documentation stages~\cite{qian2024chatdev}. MetaGPT encodes standard operating procedures into prompt sequences and coordinates work through role specialisation and structured artifacts~\cite{hong2024metagpt}. Checking and repair matter as much as division of labour. SWE-bench grades a candidate patch by whether the project's tests pass~\cite{jimenez2024swebench}. Self-Debug has a model explain and execute its code and revise the program with execution feedback such as unit-test results or failed assertions~\cite{chen2024selfdebug}. RepairAgent makes repair a tool-using loop constrained by a state machine, choosing among tools that read code, search the repository and validate patches~\cite{bouzenia2025repairagent}. AgentSpec moves constraints to runtime, expressing rules in a domain-specific language as triggers, predicates and enforcement actions that intercept an agent before and after each step~\cite{wang2026agentspec}. These frameworks and repair methods share one premise. Either an acceptance signal is given, such as tests, assertions or explicit rules, or they address a single output or a single trace. An interactive ad, however, can fail at several points. It can misread the input, choose the wrong asset, write faulty code or violate the delivery format. This paper therefore builds the end-to-end agent AdMuse Playable on the generation capability of large language models, binding the creative, its asset set and its platform package to one creative plan, returning every failed check to the stage that owns it, and retesting until it passes.
\par
\begingroup\setstretch{0.975}\Needspace{4\baselineskip}\subsection{Summary}\label{b:2.4}
Work on game generation, interactive creatives and LLM agents has advanced along each line, yet the first two still leave gaps for automated advertising. Large language models generate complete games, but this capability has not been transferred to interactive ads. Research on interactive creatives explains why the form works yet offers no method for producing it at scale. We build an agent framework, AdMuse Playable. One request passes through five stages, input understanding, creative planning, asset generation, iterative quality assurance, and platform adaptation, and becomes a deliverable interactive ad.
\par
\section{Method: From Request to Delivered Interactive Ad}\label{sec:3}
\Needspace{4\baselineskip}\subsection{Task and overview}\label{b:3.1}
AdMuse Playable is an end-to-end agent that turns a request into a deliverable interactive ad for a target platform. It produces two forms of interactive ad: a game demo ad, in which the user tries a short playable demo of the game, and a product interactive ad, in which a short interaction reveals one of the product's benefits. A request can be text, a video, a URL link or an HTML file.

The agent runs the same five stages on every request, shown in Figure~\ref{fig:3}: input understanding, creative planning, asset generation, iterative quality assurance and platform adaptation. Input understanding parses the request in the form it arrives, whether as text, video frames with audio, crawled landing-page content, or an existing ad's code and runtime. It then writes one structured understanding. This record lists the gameplay or selling points to reproduce, the six creative dimensions of assets with their origin as evidence, and the target platform and language. Creative planning turns this understanding into a creative plan, which specifies the interaction form, the gameplay or interaction flow the ad will present, and a code skeleton. Asset generation produces and checks the six asset classes (backgrounds, main visual art, UI, motion effects, sound effects and music), and fills the passing assets into the code skeleton to form the first build. Iterative quality assurance checks that build on gameplay alignment, asset quality and format compliance and returns each failed check to the stage that owns it for repair and retest. Platform adaptation repackages the accepted HTML file for a specific delivery platform. Sections~\ref{b:3.2} to~\ref{b:3.6} describe the five stages in turn.
\par
\plate{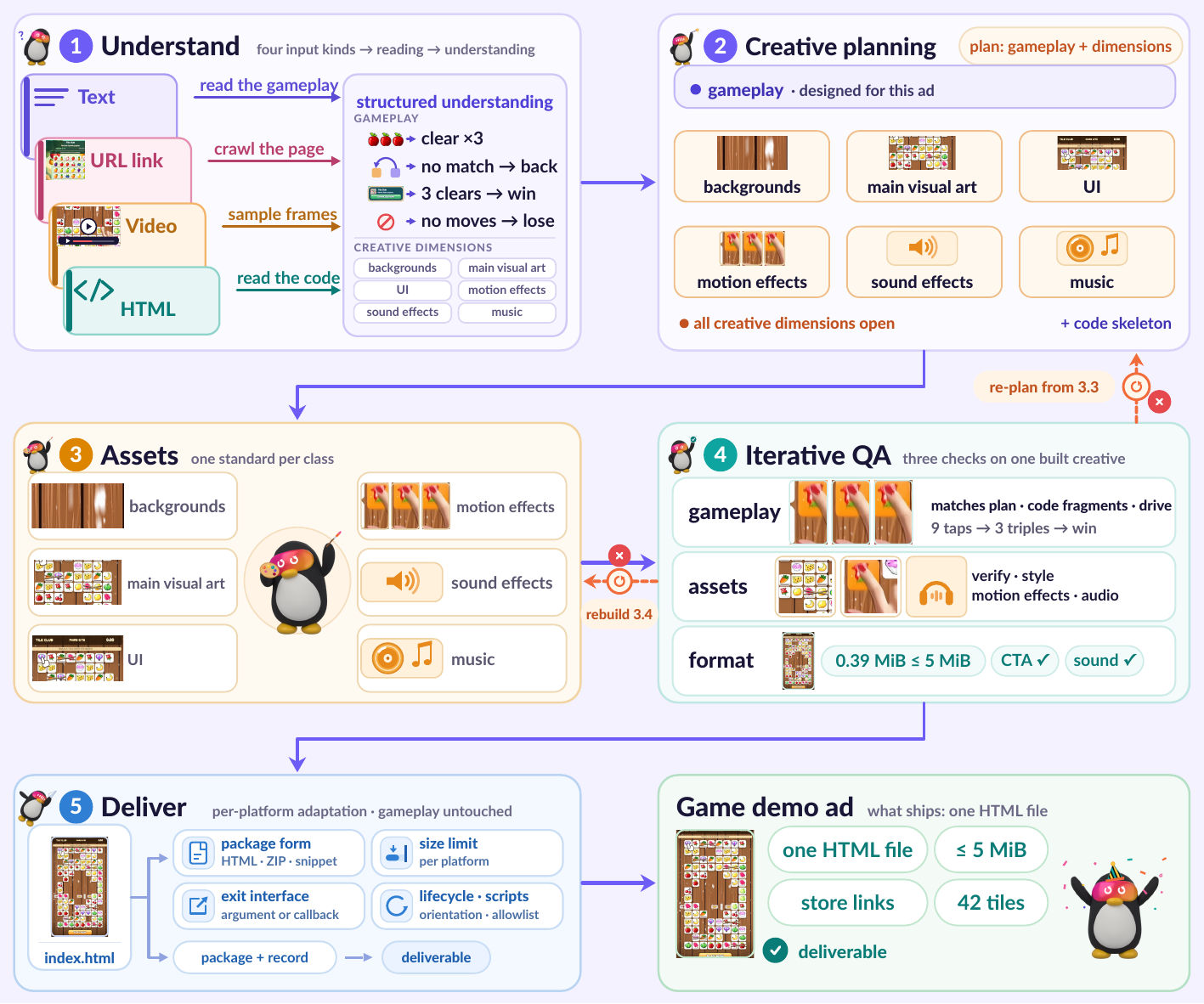}
\endgroup
\Needspace{4\baselineskip}\subsection{Input understanding}\label{b:3.2}
\textbf{\textcolor{tcblue}{Input understanding reads the input and writes a structured understanding, which records the gameplay or selling points the ad must reproduce and the assets of its six creative dimensions.}}

\textbf{Reading the input.}\quad AdMuse Playable reads four input forms: text, a video, a URL link, and HTML. Each form is first parsed with a tool suited to it, and the parsed result is then read by a model. A text description may contain a gameplay description, product information, or any request written in natural language. The language model reads it directly. A video may be a recorded playthrough of a game or an advertising video for a product. A frame-extraction tool samples the video into a sequence of frames at a fixed interval, and a multimodal model reads the frames one by one to understand the interface, the actions and the feedback each shows. The audio track is read as well. Speech is understood together with the frames, and sound effects and music are recorded separately~\cite{qian2025vcllm,cheng2025texttoedit,zhang2025videoads}. For a URL link, a crawler fetches the text, images and videos of the landing page it points to. The text is read directly, and the images and video frames are read by the multimodal model. An HTML file is first opened and run in a simulated environment so that the agent can see how the ad plays. Its code is then read to recover the gameplay and the interaction form it implements, and the images, interface elements, motion effects, sound effects and music in the code and in its referenced resources are parsed and recorded as assets under the six dimensions.

\textbf{Contents of the structured understanding.}\quad The output of this stage is one structured understanding that holds two kinds of content. The first is the gameplay or the product's selling points. For a game demo ad, the record states the gameplay: which actions the player can take, when each action is available, and what happens after it. For a product interactive ad, the record lists selling points, each stating a claim, a benefit, a situation and a constraint, and the source of the fact behind it. The second is the creative assets of the six dimensions: backgrounds (the scenes behind the gameplay or product), main visual art (the central characters or product images), UI (buttons, panels and other on-screen interface elements), motion effects (animations bound to actions and state changes), sound effects (short audio cues tied to actions and states) and music (the background track). Both kinds of content come from the intermediate results of parsing the four input forms at the previous stage. These results are first read by a multimodal model, which fills in one shared field list. Code then assembles them into one record. The parsed asset files are stored, and the record registers both their format, such as image size, resolution and audio length, and the part of the input they came from. Each entry records its origin, such as the passage, frame, page position or code position it came from, and is delivered with the record as evidence. Anything the input does not provide is marked missing. The record also names the target platform and the target language, and passes directly downstream. Creative planning takes the gameplay or selling points and the six dimensions of assets from it, and iterative quality assurance uses it to check whether the creative plan reflects the input.
\par
\Needspace{4\baselineskip}\subsection{Creative planning}\label{b:3.3}
\textbf{\textcolor{tcblue}{Creative planning takes the structured understanding produced by the input-understanding stage as its starting point: it designs the gameplay and the creative assets built around it for the ad, and, as the user requires, determines which creative dimensions stay unchanged, which are to be modified, and which the agent designs on its own.}}

\textbf{Contents of the creative plan.}\quad An interactive ad takes one of two forms, a game demo ad or a product interactive ad. Creative planning first decides from the structured understanding which form the request requires, and then treats each form separately. For a game demo ad, the plan builds on the understood gameplay and designs one that remains faithful to the original game while appealing to the player: which actions the player can take, when each is available, and what happens after it. A product interactive ad has no gameplay of its own. The plan designs an appropriate interaction pattern for it, such as lifting a lid, a simulated trial or a lucky draw, and links the appeal of the interaction to the selling points the ad conveys. In addition to the gameplay or the interaction flow, an interactive ad needs attractive creative assets in six dimensions: backgrounds, main visual art, UI, motion effects, sound effects and music. For each dimension, the plan states the content (e.g., a product photo or a background image) and the format (e.g., image size and resolution), so that downstream asset generation follows the plan strictly. Finally, the plan selects an appropriate code framework from a preset template library as the starting point for the code that follows, and records, for each code fragment in that skeleton, the interaction behaviour it implements and where it sits, so that later stages can verify that none is missing or altered.

\Needspace{6\baselineskip}
\textbf{The planning process.}\quad The result of input understanding is the input to creative planning. It carries the modality of the original input, the creative assets parsed from that input, and the corresponding gameplay or selling-point information. Depending on the modality of the original input, the input to creative planning falls into two kinds. The first kind is the understanding result and creative assets parsed from text, video or a URL link (from scratch). Planning determines what is to be reproduced from the understood gameplay, mainly the gameplay or selling points of the original game, and the agent reproduces the specific design of the six creative dimensions from the parsed creative assets. As the top of Figure~\ref{fig:4} shows, once text, video or a URL link has been understood into gameplay and creative assets, the agent reconstructs the design of the six dimensions from these assets and matches them to the gameplay. The second kind is the understanding result and creative assets parsed from an accepted interactive HTML ad (derivation). Planning freezes the understood gameplay or selling points and updates the remaining creative dimensions as the user requires, while the agent designs more attractive creative assets on its own. As the bottom of Figure~\ref{fig:4} shows, after the accepted ad is understood, its gameplay is frozen. In the fruit$\rightarrow$candy theme swap, only backgrounds, main visual art, motion effects and sound effects are modified, while UI and music remain unchanged. The process runs in a fixed order. Planning first fixes the ad form and then designs the gameplay or interaction flow. Finally, as the user requires, each creative dimension is kept unchanged, modified as requested, or designed by the agent on its own. The output of planning is fixed before any asset is generated, so that iterative quality assurance can verify the creative against the planned gameplay and check every change one by one. Any change beyond the allowed scope is returned to creative planning.
\plate{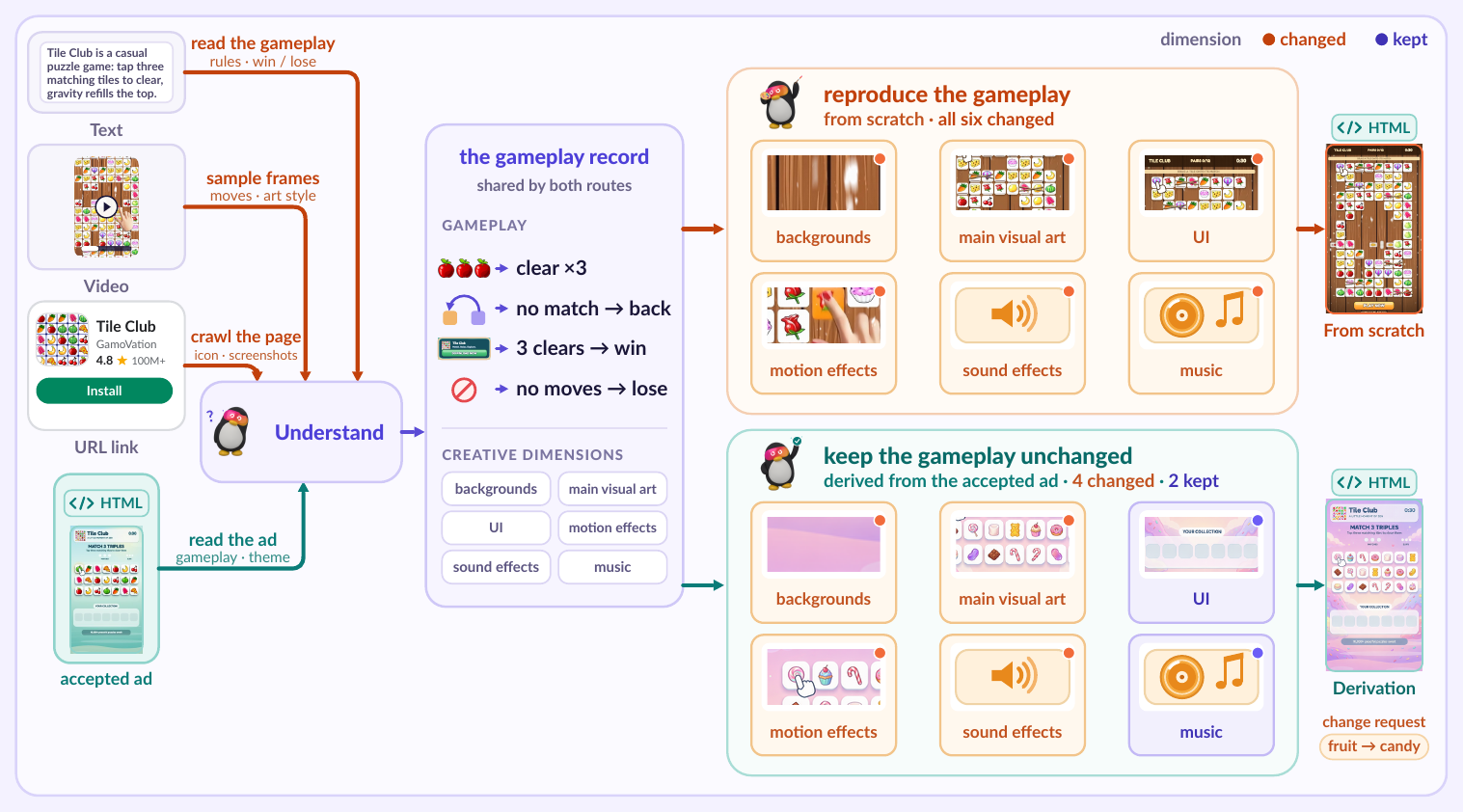}
\par
\Needspace{4\baselineskip}\subsection{Asset generation}\label{b:3.4}
\textbf{\textcolor{tcblue}{Asset generation produces the ad's assets class by class, checks them, fills the passing assets into the code skeleton fixed in the creative plan to form the first build of the ad, and repairs the build's code and format defects before the build moves on.}}

\textbf{Asset classes.}\quad The ad has six classes of assets: backgrounds, main visual art, UI, motion effects, sound effects and music. The first four make up the visual elements of the ad, and the last two make up its audio elements. At this stage, the agent generates every class to the same standard. The assets must be attractive, well composed, consistent in style, and faithful to the gameplay or selling point in the creative plan.

\textbf{Visual elements.}\quad Among the visual elements, backgrounds, main visual art and UI are generated in the form and content that the creative plan specifies for each class, by one of two methods. Repetitive UI elements are drawn with code, and main visual art is generated with an image-generation model~\cite{chen2025caig,wang2025mirror}. Motion effects are generated as code. For each effect, the agent writes a keyframe animation over the generated assets and records a trigger, a duration, an easing curve and properties such as translation, scale and opacity. It inserts the effect into the runtime and binds it to that trigger. The sprites the effect needs are produced with the image-generation model alongside the visual they animate.

\textbf{Audio elements.}\quad Sound effects and music are first looked up in a library of finished sound effects and tracks. Following the mood, pace and action cues of the creative plan, the agent takes the closest match. When no entry fits, the cue is produced by a procedural synthesizer, which renders it from a parameterized recipe of oscillators, filters, envelopes and reverb without calling a generative model. The audio actually used is entered in an audio inventory, which lists the sound effects and tracks in the build.

\textbf{Assembling the assets.}\quad Once the assets pass their checks, a provenance record~\cite{buneman2001provenance,c2pa2025spec} lists the source of every asset, so that each delivered file can be traced back to its origin. The passing assets then fill the code skeleton fixed in the creative plan, the remaining code is completed, and the result forms the first build of the ad, which iterative quality assurance then checks in turn.
\par
\Needspace{4\baselineskip}\subsection{Iterative quality assurance}\label{b:3.5}
\textbf{\textcolor{tcblue}{Iterative quality assurance checks the built ad against its creative plan and the format rules, on three areas (gameplay alignment, asset quality and format compliance) and returns every failed check to the stage that owns it for repair and retest.}}

\textbf{Gameplay alignment.}\quad Gameplay alignment checks whether the built ad presents the gameplay or interaction flow that its creative plan designs. The check has two steps. The first reviews the code implementation against the creative plan. It determines from the plan what the ad should look like, compares the build with it, and checks the code fragments the plan records one by one to confirm that none is missing. The second runs the built ad in a simulated environment, drives it with the operations the plan designs, and checks that the output follows the plan and each operation happens as specified. For a game demo ad, the check confirms that the game runs from the first screen to a win or loss ending, includes an interaction tutorial and a final call-to-action pop-up, offers at least one clear action (such as tap, drag or swipe), waits for a valid player action before continuing, and behaves as the plan specifies. For a product interactive ad, the same check follows the interaction flow the plan designs, from entry through the selling points in order. When the planned gameplay or creative dimensions do not match the structured understanding, or when the plan itself is unclear or unsound, the build is returned to creative planning (Section~\ref{b:3.3}) for a new plan. When the code implementation has a bug, it is returned to asset generation (Section~\ref{b:3.4}), where the code is rewritten.

\textbf{Asset quality.}\quad Asset quality checks the generated assets on three points: whether they match the creative plan, whether they have quality defects, and whether they are attractive. Each asset must serve the gameplay or selling point the plan designed it for, and be consistent with the others. For backgrounds, main visual art and UI, the check confirms that they match the creative plan, share one visual style and leave no clear contradiction between them. For motion effects, it mainly checks that each effect appears in the interaction scene where it belongs, that its action matches the user operation and the resulting state, and that it fits the overall visual style. The record keeps the version of the motion-effects asset and of the tool that produced it. Audio is played in a browser window, where the check verifies loudness, listening quality and duration. A failed asset, together with its failed check item, is returned to asset generation (Section~\ref{b:3.4}).

\textbf{Format compliance.}\quad Before the ad is adapted to any particular platform, format compliance checks whether it meets the common format and runtime rules of a deliverable interactive ad, covering file size, references, the call to action, sound and embedding~\cite{macklon2022html5bugs,taesiri2024glitchbench,taesiri2025videogameqa}. The call to action (CTA) is the button or prompt in the ad that invites the user to click. The check has two parts, run one after the other. The first looks at the file, which must stay within the common 5\,MiB limit and add no reference, link or API beyond what the format allows. The second looks at the call to action and at sound, and both must meet the format rules and the runtime rules of the delivery platform on which the ad runs. The ad stays silent until a genuine user interaction occurs~\cite{google2025autoplay}. Where the platform allows it, tapping outside a gameplay or interaction element can turn the sound on without advancing the ad. When the ad has a destination, such as a landing page or app-store link to open, the ending presents a download call to action and the gameplay loop does not start again~\cite{iab2017mraid,iab2018mraidbp}. A failed check is returned to asset generation (Section~\ref{b:3.4}), and the ad is rebuilt and tested again on all three checks. Figure~\ref{fig:5} follows one creative through these checks. A derived candy creative of Tile Club passes gameplay alignment and format compliance, yet fails asset quality because two visual assets are missing and have left two cells of its derived board blank. The missing tiles are drawn in, the revised creative is tested again on all three checks, and once all pass it ships as a game demo ad.
\par
\plate{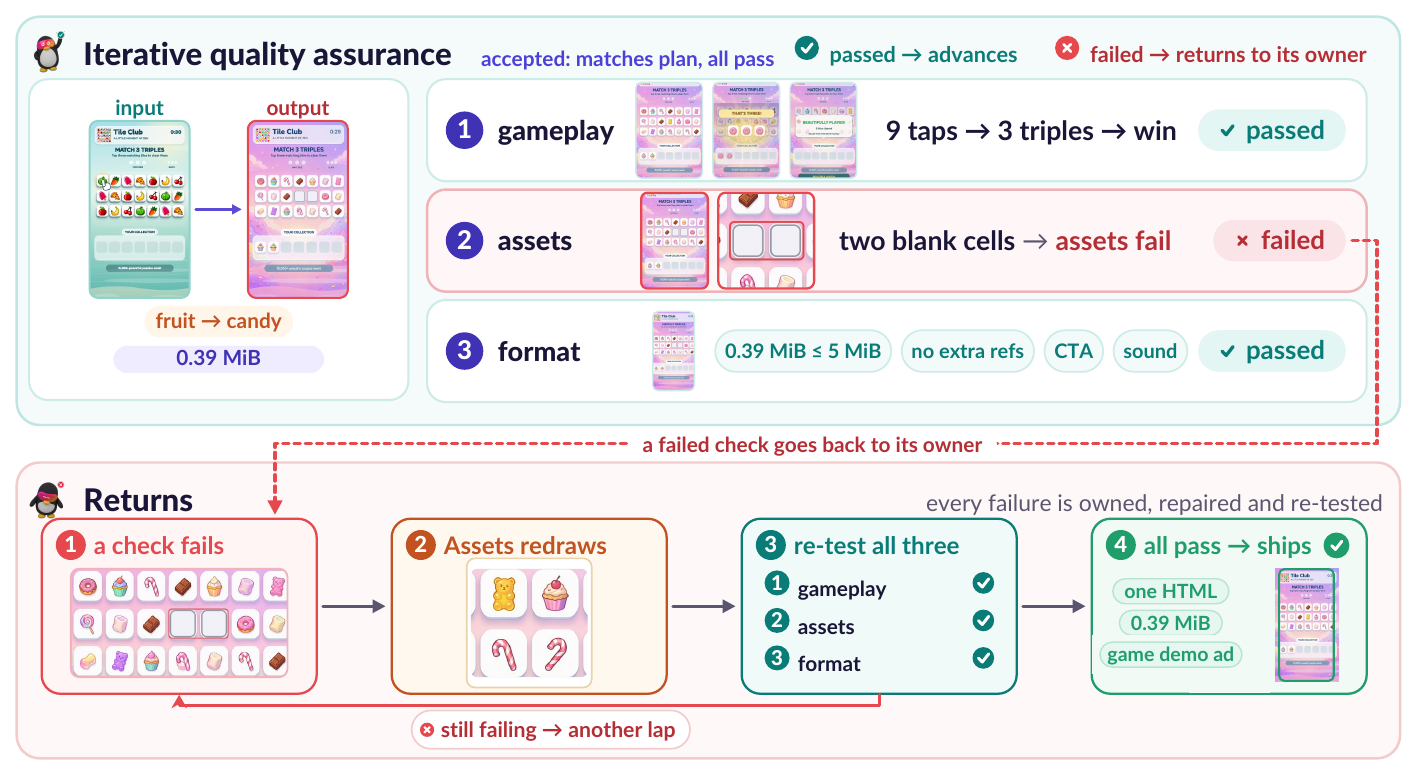}
\Needspace{4\baselineskip}\subsection{Platform adaptation}\label{b:3.6}
\textbf{\textcolor{tcblue}{Once an ad passes quality assurance, platform adaptation repackages the accepted HTML file for a specific delivery platform and its own format rules.}}

\textbf{Platform requirements.}\quad We adapt ads to several mainstream delivery platforms, whose format requirements differ across six areas~\cite{wang2026agentspec}:
\begin{itemize}\setlength{\topsep}{1pt}\setlength{\parskip}{0pt}\setlength{\itemsep}{0.5pt}\setlength{\leftmargin}{1.2em}
\item \textbf{Package form:} what the ad files look like when handed to the platform. Self-service platforms let the advertiser upload the creative directly and accept a single HTML file or a ZIP archive; bid-response platforms receive a piece of ad code in each bid request.
\item \textbf{Size limit:} how large an ad package may be in total. Each platform sets its own limit, and some platforms also cap the size of any single file inside the package.
\item \textbf{Exit interface:} the call an ad uses to open a landing page or an app store. Some platforms pass the destination address as an argument; on others the ad calls a callback set in the platform's back end.
\item \textbf{Lifecycle, orientation and scripts:} which lifecycle events the platform signals (such as load, impression or close), whether the ad must declare landscape or portrait orientation, and which scripts it may keep (the script allowlist) all differ across platforms.
\end{itemize}
These requirements are kept in the agent's memory, and adaptation takes the ones it needs. When a platform updates them, packages built under the older version are checked again.

\textbf{Adaptation scope.}\quad Adaptation keeps the gameplay, assets and interactions as they are and changes only the platform-facing format and interfaces, so that the same deliverable is adapted to different platforms and becomes a package that can be launched with one click. Adaptation fixes the target platform, takes its requirements from the agent's memory, and works in three steps. The first arranges the files in the package form the platform requires, brings the package under the size limit, declares the screen orientation and lifecycle events, and keeps only the scripts the platform allows. The second rewrites the exit interface into the form the platform accepts while leaving the destination address unchanged. The third runs the package through the platform's pre-submission checks, item by item, on the very package that will be submitted.

\textbf{Deliverables.}\quad The stage outputs two things: a delivery package for the target platform, and a record naming the target platform and the version of the requirements it was built against. The package is the deliverable, and the record must match the file that was actually checked, so whenever the requirements are updated, any package rebuilt under them is checked again before delivery.
\par
\Needspace{9\baselineskip}\section{Experiments}\label{sec:4}
\Needspace{4\baselineskip}\subsection{Research questions}\label{b:4.1}In this section, we design experiments to evaluate how well AdMuse Playable generates interactive ad creatives and what they cost, and answer four research questions. RQ1: When producing an interactive ad creative, does AdMuse Playable, using the same base model as a general agent, achieve a higher pass rate and a higher mean score for its build? RQ2: When one stage is removed from AdMuse Playable, how do the build, pass rate and mean score change, and where does the failure appear? RQ3: Compared with manual production and general agents, what are the average time and cost of AdMuse Playable in producing interactive creative ads? RQ4: How do the interactive ad creatives delivered so far perform in live delivery? The rest of this section is organised as follows: Section~\ref{b:S4.2} describes the experimental setup and evaluation criteria, Section~\ref{b:S4.3} reports the main comparison and the ablation results, Section~\ref{b:S4.4} gives the time, cost and online results, and Section~\ref{b:S4.5} presents three routes as example runs of the full agent.
\par
\stagehead{Design and measures}%
{}\label{b:S4.2}
\Needspace{3\baselineskip}\subsubsection{Test items and comparison variants}\label{b:4.2}The test set is selected from the platform's real production and live delivery records. It contains 40 test items covering 25 games in ten categories, three to five per category: match-three and mahjong 5, sort 4, escape and car-jam 4, number and word 5, jigsaw and colouring 3, block and merge 4, find-the-difference and sensory 4, board and card 4, sports 4, and mid-core 3. By input form, the set holds 15 playable ads given as HTML, 7 gameplay videos, 9 store or product links and 9 text descriptions. Appendix~\ref{b:A.3} states the rules fixed for the set. An input card fixes the input form (text, a video, a URL link or HTML), the input content (the text brief, the gameplay video, the link or the playable-ad HTML file) and the target locale.

We compare three kinds of production on the same input cards. \emph{AdMuse Playable} runs its five stages once. \emph{Manual production} is one designer of interactive ads, working alone from the same card on the same 40 test items. A \emph{general agent} completes the job with the same card and tools on the Tencent Muse platform. We run two variants, GPT-6.1-Sol and DeepSeek-V4.1-Flash. Each variant runs each test item once.

Four measures follow the practice of empirical software engineering~\cite{wohlin2012experimentation,runeson2009guidelines,basili1994gqm}: whether one pass yields a usable creative; the mean score of two independent reviewers on the five-dimension rubric; the average completion time per test item; and cost per test item and per usable creative on a common basis. Section~\ref{b:4.8} reports how the creatives performed live, measured by impressions, clicks, spend and click-through rate.
\par
\Needspace{3\baselineskip}\subsubsection{Pass criteria and scoring rubric}\label{b:4.3}A creative is counted as a pass only when it clears the hard gate of each of the five dimensions for the file returned by a single run, with no manual repair afterwards: (i) gameplay or claim fidelity, with the build keeping the gameplay or selling point of the input and, in a derivation, the frozen gameplay core; (ii) playability and completion, with a path from the first screen to a win or loss ending, no dead end, no blocked legal alternative action and a host exit the user can still reach; (iii) asset fit, with all assets required by the layout and creative plan present and serving the gameplay or claim, and no blank cell, placeholder or pixelated art; (iv) specification and compatibility, with the file opening offline without external files, staying within 5\,MiB on a mobile viewport, playing no sound before the first touch and using an exit interface that works on the target platform; and (v) guidance and copy, with a first-screen guide, a working call-to-action or store link, and correct and complete copy. The file must also be the one this run produced, not a later or hand-edited build. A single failed gate fails the run, whatever its scores, and a disputed case counts as not passed. The pass rate is the number of test items passed divided by the number tested, reported as a count and a percentage. As in agent benchmarks, each run counts once as a success or a failure~\cite{jimenez2024swebench,zhou2024webarena,koh2024visualwebarena}.

Each of these five dimensions is scored on five anchored levels, from 1 (fails) to 5 (meets the request), and Appendix~\ref{b:A.4} gives every anchor. Two independent reviewers rate every creative blind to its variant. The score of a creative is the mean of their ratings across the five dimensions, and where they differ by more than one level on a dimension, a third reviewer sets that dimension. The share of dimension ratings settled this way is given in Table~\ref{tab:4}. The agent's own gate records describe the production process only and play no part in deciding whether a creative is accepted or how the reviewers score it.
\par
\stagehead{Main test and ablations}%
{}\label{b:S4.3}
\Needspace{3\baselineskip}\subsubsection{Main comparison}\label{b:4.4}Table~\ref{tab:4} reports the main comparison of the five variants. Across the 40 test items, a single pass of AdMuse Playable yielded a usable creative for 34 (85.0\,\%) with GPT-6.1-Sol as its base model and for 31 (77.5\,\%) with DeepSeek-V4.1-Flash, against 60.0\,\% (24) and 45.0\,\% (18) for the GPT-6.1-Sol and DeepSeek-V4.1-Flash general agents and 32.5\,\% (13) for manual production. The mean score was 4.59 and 4.35 for the two AdMuse Playable variants, against 4.03 and 3.64 for the general agents and 3.14 for manual production. Pass rate and mean score rank the five variants in exactly the same order (Panel A).

\tabstart{4}{One-pass results of the comparison variants on the same 40 test items. Score is the mean of two blind reviewers over five dimensions (1--5), with 6.8\,\% of ratings settled by a third reviewer. General agents use Tencent Muse; AdMuse Playable runs on the base model named in parentheses. Panel B gives gaps to the comparator (positive: ahead) in percentage points and score points; best value per column in bold.}
\panelname{A. Five comparison variants}
\begin{tabularx}{\linewidth}{@{}YQ{.170\linewidth}Q{.170\linewidth}@{}}
\toprule
\textbf{Variant} & \rh{One-pass\\pass (\%)} & \rh{Mean score\\(1--5)}\\
\midrule
Manual production & 32.5 & 3.14 \\
DeepSeek-V4.1-Flash (general agent) & 45.0 & 3.64 \\
GPT-6.1-Sol (general agent) & 60.0 & 4.03 \\
AdMuse Playable (DeepSeek-V4.1-Flash) & 77.5 & 4.35 \\
AdMuse Playable (GPT-6.1-Sol) & \textbf{85.0} & \textbf{4.59} \\
\bottomrule
\end{tabularx}
\panelname{B. Gaps of each AdMuse Playable variant}
\begin{tabularx}{\linewidth}{@{}Q{.196\linewidth}YQ{.134\linewidth}Q{.122\linewidth}@{}}
\toprule
\textbf{AdMuse Playable} & \textbf{Comparator} & \rh{Pass-rate gap\\(pp)} & \rh{Score gap\\(points)}\\
\midrule
DeepSeek-V4.1-Flash & DeepSeek-V4.1-Flash (general agent) & 32.5 & 0.71 \\
DeepSeek-V4.1-Flash & Manual production & 45.0 & 1.21 \\
GPT-6.1-Sol & GPT-6.1-Sol (general agent) & 25.0 & 0.56 \\
GPT-6.1-Sol & Manual production & \textbf{52.5} & \textbf{1.45} \\
\bottomrule
\end{tabularx}
\tabend

Three conclusions follow from these results:
\begin{itemize}\setlength{\topsep}{2pt}\setlength{\parskip}{0pt}\setlength{\itemsep}{1pt}\setlength{\leftmargin}{1.4em}
\item With the base model held fixed, AdMuse Playable leads the general agent by 25.0 percentage points and 0.56 score points with GPT-6.1-Sol, and by 32.5 points and 0.71 with DeepSeek-V4.1-Flash (Panel B). The gain is therefore consistent with the production process that AdMuse Playable adds (input understanding, creative planning, asset generation and quality assurance).
\item The process advantage outweighs the base-model advantage. AdMuse Playable on DeepSeek-V4.1-Flash surpasses the GPT-6.1-Sol general agent on both pass rate and mean score.
\item Manual production ranks last of the five variants on both measures (32.5\,\%, 3.14). A single designer working alone from the same card without the pipeline's reading, asset generation and quality checks returns the fewest usable creatives, and the gap to AdMuse Playable is the widest of all in Panel B (45.0 and 52.5 percentage points; 1.21 and 1.45 score points).
\end{itemize}
\par
\begingroup\setstretch{0.96}\Needspace{3\baselineskip}\subsubsection{Ablation design and interventions}\label{b:4.5}For RQ2, we ablate the full AdMuse Playable agent (DeepSeek-V4.1-Flash) by removing one whole stage (input understanding, creative planning, asset generation or quality assurance) and keeping the remaining stages and the budget unchanged on the same 40 test items~\cite{wohlin2012experimentation,runeson2009guidelines}. The aim is to establish what remains of the build when any single stage is removed: whether it still ships, and where it fails. Panel A of Table~\ref{tab:5} gives the four designs and the build that each removal leaves.

\tabstart{5}{Ablation variants: one stage removed whole, and the build that remains. All rows cover the same 40 test items once; the first row is the full AdMuse Playable (DeepSeek-V4.1-Flash) baseline. Scores are two blind reviewers' means over the rubric of Table~\ref{tab:3} (1--5); the last column counts failures in the variant's stage family (U, P, A or Q), and bold marks the best value per column. Panel A lists each removal's build; Figure~\ref{fig:8} shows the four outputs.}
\renewcommand{\arraystretch}{0.96}
\panelname{A. Design}
{\footnotesize
\begin{tabularx}{\linewidth}{@{}P{.070\linewidth}P{.232\linewidth}YP{.195\linewidth}@{}}
\toprule
\textbf{Variant} & \textbf{Stage removed} & \textbf{Build after removal} & \textbf{Failure family} \\
\midrule
U0 & Input understanding: raw inputs only, no rule reading & A build whose gameplay contradicts the input; here a Number Match build accepts equal tiles only, so 8+2 does not clear & Understanding \\
P0 & Creative planning: no plan, no dimension table, no frozen core & A build with no CTA target and a dead-end outcome; here the winning card has no PLAY NOW button & Planning \\
A0 & Asset generation: code skeleton only & A build that runs the code skeleton and planned layout without generated art or sound; here the palette and cells keep their base layout & Assets \\
Q0 & Iterative QA: gates, evidence check and repair off & A build that ships unchecked: here any three tiles clear as a triple, and the apple art ships pixelated & QA \\
\bottomrule
\end{tabularx}}
\panelname{B. Outcome and mean dimension scores}
{\footnotesize
\begin{tabularx}{\linewidth}{@{}YQ{.064\linewidth}Q{.064\linewidth}Q{.094\linewidth}Q{.098\linewidth}Q{.072\linewidth}Q{.072\linewidth}Q{.082\linewidth}Q{.098\linewidth}@{}}
\toprule
\textbf{Variant} & \rh{Pass\\(\%)} & \rh{Mean\\score} & \rh{Gameplay} & \rh{Playability} & \rh{Asset} & \rh{Spec.} & \rh{Copy} & \rh{Failures\\(family)}\\
\midrule
AdMuse Playable (DeepSeek-V4.1-Flash) & \textbf{77.5} & \textbf{4.35} & \textbf{4.45} & \textbf{4.40} & \textbf{4.25} & \textbf{4.30} & \textbf{4.35} & -- \\
U0 & 20.0 & 2.61 & 1.60 & 2.90 & 2.80 & 3.10 & 2.65 & 32 \\
P0 & 27.5 & 2.92 & 3.30 & 2.10 & 3.20 & 3.20 & 2.80 & 29 \\
A0 & 32.5 & 3.06 & 3.65 & 3.20 & 1.65 & 3.15 & 3.65 & 27 \\
Q0 & 45.0 & 3.41 & 3.80 & 3.50 & 3.15 & 2.85 & 3.75 & \textbf{22} \\
\bottomrule
\end{tabularx}}
\tabend

Removing input understanding (U0): planning and generation receive raw inputs only, with no testable reading of the rules. A build is still produced, but its gameplay contradicts the input. Rules are guessed, so the build plays by a rule the input does not state, and the failure is counted in the understanding family.

Removing creative planning (P0): generation receives no creative plan, no dimension table and no frozen core. Without a plan the interaction and interface are assembled ad hoc and the outcome has no usable call to action or store link. Failures are counted in the planning family.

Removing asset generation (A0): the build keeps the code skeleton fixed in the creative plan. Art slots carry no generated art and audio slots no generated sound, so the layout runs on the planned frame without any of its visual assets. All failures are counted in the asset family.

Removing iterative QA (Q0): the static gates, the evidence check and self-repair are all switched off, and the build ships without any check at all. Defects go out with the build. They include clearing a tile combination the game's rule does not allow, shipping a pixelated visual asset, or producing a build the host rejects for size, links or audio. All failures are then counted in the QA family.

Figure~\ref{fig:8} shows the outputs of the four ablation variants, one card per stage family (U, P, A, Q). In each card, the left panel plays the delivered full-chain build, and the right panel plays the output of the ablation variant with that stage removed, recorded under the same input. The pair holds the test item and input fixed and varies only the stage removed, so it shows what that stage contributes to the delivered build. Reviewers blind to the variant apply the same checks and rubric to the baseline and the ablation outputs and record pass or fail, the mean score, the failure family and the first observed stage failure. Each defect is counted under one failure family (Panel A of Table~\ref{tab:5}) and lowers one of the five rubric dimensions (Table~\ref{tab:3}). Section~\ref{b:4.6} analyses the four ablation variants one by one.
\par
\plate{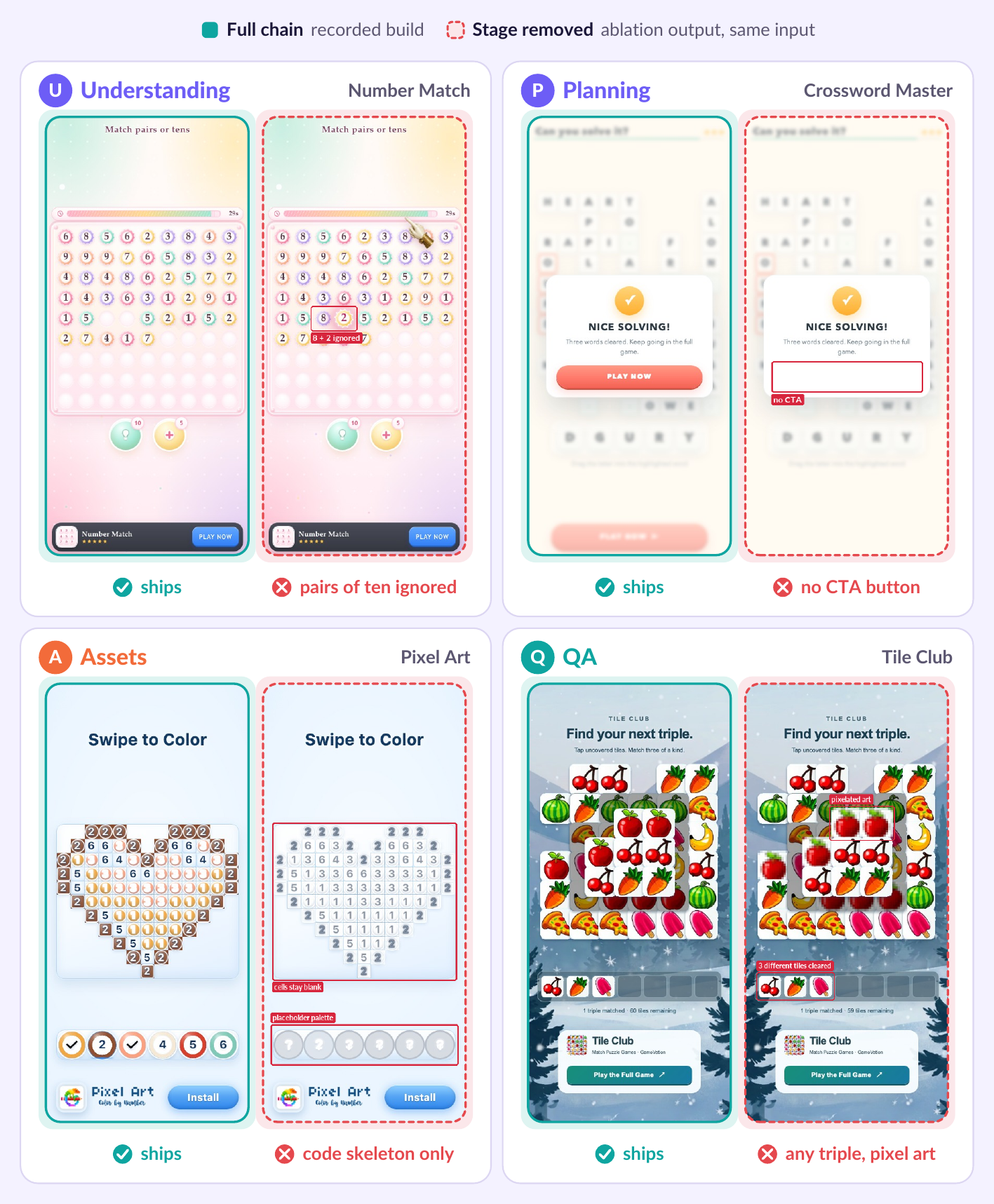}
\Needspace{3\baselineskip}\subsubsection{Ablation results and failure attribution}\label{b:4.6}Panel B of Table~\ref{tab:5} reports the RQ2 results variant by variant against the full AdMuse Playable (DeepSeek-V4.1-Flash) baseline (77.5\,\% pass, mean 4.35), and Figure~\ref{fig:8} shows the defect that each removal leaves on the play screen. Every removal lowers both measures, the loss is largest when the earliest stage is removed (U0, then P0, A0 and Q0), and in each variant the largest dimension drop falls on the dimension the removed stage directly supplies. Without input understanding, the pass rate falls to 20.0\,\% and the mean score to 2.61, with gameplay or claim fidelity falling furthest (4.45 to 1.60), because the rules are never read and can only be guessed. On the U0 card, the build clears equal tiles only, so tapping the adjacent 8 and 2 does nothing while the delivered build clears the pair, an understanding error. Without creative planning, the pass rate falls to 27.5\,\% and the mean score to 2.92, with playability and completion falling furthest (4.40 to 2.10), because there is no dimension table, frozen core or call to action. The P0 card ends on ``NICE SOLVING!'' with no PLAY NOW button, a dead end with no exit through the host, a planning error. Without asset generation, the pass rate falls to 32.5\,\% and the mean score to 3.06, with asset fit falling furthest (4.25 to 1.65), because the build keeps only the code skeleton and the planned layout. The A0 card shows the palette and cells drawn from the code skeleton alone, an asset error. Without the QA bundle the effect is smallest. The pass rate is 45.0\,\% with a mean score of 3.41, and specification and compatibility falls furthest (4.30 to 2.85), because the gates, the evidence check and repair are off and defects ship with the build. The Q0 card clears any three tiles as a triple and ships the apple art pixelated, a QA error. Every failed test item is coded in the failure family of the stage that was removed~\cite{basili1994gqm,kitchenham2004procedures} (Panel B gives 32, 29, 27 and 22 of 40 for U0, P0, A0 and Q0). Because each variant removes one stage and keeps the remaining stages and the budget unchanged, its loss tracks that stage. For QA, the gates, the evidence check and self-repair are evaluated together, as coverage and effectiveness measure two different properties of a test suite~\cite{inozemtseva2014coverage}.
\par
\endgroup
\stagehead{Time, cost and online results}%
{}\label{b:S4.4}
\Needspace{3\baselineskip}\subsubsection{Time and cost}\label{b:4.7}For RQ3, time is the elapsed duration of one run. It sums the five stage timings for AdMuse Playable, the single loop for a general agent, and the reported working hours converted to hours per test item for manual production, all on the same 40 test items~\cite{wohlin2012experimentation}. Table~\ref{tab:6} gives, for every variant, the average time per test item, the cost per test item and the cost per usable creative. The two costs answer two different questions. Cost per test item is the mean production cost of one test item, while cost per usable creative divides it by the variant's pass rate (Table~\ref{tab:4}), so that a variant that fails on a test item carries the cost of that failure into each usable creative it does produce. Table~\ref{tab:A6} divides the cost by resource rather than by stage: labour, model and tool calls, licensing and capacity, and rework. Appendix~\ref{b:A.6} gives the full accounting basis.

\tabstart{6}{Production time and cost by variant. Mean elapsed time per test item and mean cost per test item and per usable creative on the common basis of Table~\ref{tab:A6}; manual production's time includes review and rework. Best value in each column in bold.}
\begin{tabularx}{\linewidth}{@{}YQ{.140\linewidth}Q{.160\linewidth}Q{.260\linewidth}@{}}
\toprule
\textbf{Variant} & \rh{Average time\\(min)} & \rh{Cost per\\test item\\(USD)} & \rh{Cost per usable creative\\(USD)}\\
\midrule
Manual production & 370 & 86.00 & 264.62 \\
DeepSeek-V4.1-Flash (general agent) & 70 & 6.00 & 13.33 \\
GPT-6.1-Sol (general agent) & 30 & 9.00 & 15.00 \\
AdMuse Playable (DeepSeek-V4.1-Flash) & 42 & \textbf{4.50} & \textbf{5.81} \\
AdMuse Playable (GPT-6.1-Sol) & \textbf{16} & 5.60 & 6.59 \\
\bottomrule
\end{tabularx}
\tabend

Three conclusions follow from these results:
\begin{itemize}\setlength{\topsep}{2pt}\setlength{\parskip}{0pt}\setlength{\itemsep}{1pt}\setlength{\leftmargin}{1.4em}
\item The full chain is faster on either base model. It takes 16 and 42 minutes per test item against 30 and 70 minutes per test item for the general agent on the same model and 370 minutes for manual production, which takes about 23 and 9 times as long as the full chain.
\item It is also clearly cheaper on the common cost basis, at USD~5.60 and USD~4.50 per test item against USD~9.00 and USD~6.00 for the two general agents and USD~86.00 for manual production, so time and cost fall together rather than one of them being traded for the other.
\item Cost per usable creative widens the gap because the pass rate enters its denominator. Against the general agent on the same base model, the advantage grows from 1.3--1.6 times per test item to about 2.3 times, and against manual production from 15--19 to 40--45. AdMuse Playable (DeepSeek-V4.1-Flash) at USD~5.81 per usable creative is the cheapest entry in Table~\ref{tab:6}, below AdMuse Playable (GPT-6.1-Sol) at USD~6.59 and far below the GPT-6.1-Sol general agent at USD~15.00.
\end{itemize}
\par
\Needspace{5\baselineskip}\begingroup\setstretch{0.975}\Needspace{3\baselineskip}\subsubsection{Online results}\label{b:4.8}For RQ4, we use the live-delivery dashboard of the team's playable-ad accounts. The data cover eight accounts over the most recent seven days. Creatives delivered by AdMuse Playable form one group. All other playable ads in the same accounts form the comparison group. Both rows are read from one pool. Each group's share of creatives, seven-day spend, impressions and clicks is taken against the pool total, so the two rows sum to 100\,\% in every share column. CTR is a rate rather than a share: clicks over impressions (Appendix~\ref{b:A.7}).

Table~\ref{tab:7} sets the two rows side by side on these shares and on CTR. AdMuse Playable holds 14.8\,\% of the creatives and 12.1\,\% of the impressions, but 24.4\,\% of the clicks and 33.1\,\% of the seven-day spend. Its CTR is 67.6\,\%, against 28.9\,\% for the other playable ads.

\tabstart{7}{Live delivery of playable ads over seven days. Eight live accounts; columns 2--5 give each group's share of the same seven-day playable pool (creatives, spend, impressions, clicks), so the two rows sum to 100\,\% per column. CTR is a rate, not a share: group clicks over group impressions.}
\begin{tabularx}{\linewidth}{@{}YQ{.105\linewidth}Q{.085\linewidth}Q{.130\linewidth}Q{.090\linewidth}@{\hspace{1.8em}}Q{.100\linewidth}@{}}
\toprule
\textbf{Group} & \rh{Creatives\\(\%)} & \rh{Spend\\(\%)} & \rh{Impressions\\(\%)} & \rh{Clicks\\(\%)} & \rh{CTR\\(\%)}\\
\midrule
Other playable ads & 85.2 & 66.9 & 87.9 & 75.6 & 28.9 \\ 
AdMuse Playable & 14.8 & 33.1 & 12.1 & 24.4 & 67.6 \\ 
\bottomrule
\end{tabularx}
\tabend

On the measures the dashboard reports, AdMuse Playable creatives do better than the other playable ads in the same eight accounts, as the two points below show:
\begin{itemize}\setlength{\topsep}{2pt}\setlength{\parskip}{0pt}\setlength{\itemsep}{1pt}\setlength{\leftmargin}{1.4em}
\item They draw more interaction than their share of the creatives would suggest. At 14.8\,\% of all creatives, they take 24.4\,\% of the clicks and 33.1\,\% of the spend, and their CTR of 67.6\,\% is 2.34 times the 28.9\,\% of the other playable ads in the same accounts over the same seven days.
\item With fewer impressions, they drew more clicks. From 12.1\,\% of the impressions, AdMuse Playable creatives took 24.4\,\% of the clicks, twice their impression share.
\end{itemize}
\par
\endgroup
\stagehead{Three routes as example runs}%
{The three example routes below share one common pattern. Their inputs differ: a brief, a video or a link for the from-scratch route, a delivered ad and a declared change for derivation, and product assets with one action for the product interactive route. In each, the input first fixes what the ad must keep (the rules of a game read from a video or a brief, the gameplay and code of an accepted ad, or the product assets and one action), and the delivered build stays within that core at every stage.}\label{b:S4.5}
\Needspace{3\baselineskip}\subsubsection{From-scratch route}\label{b:4.9}In the from-scratch route, the input is a text brief, a gameplay video or a store or product link. Figure~\ref{fig:9} shows two runs from input to delivered game demo ad.

\plate{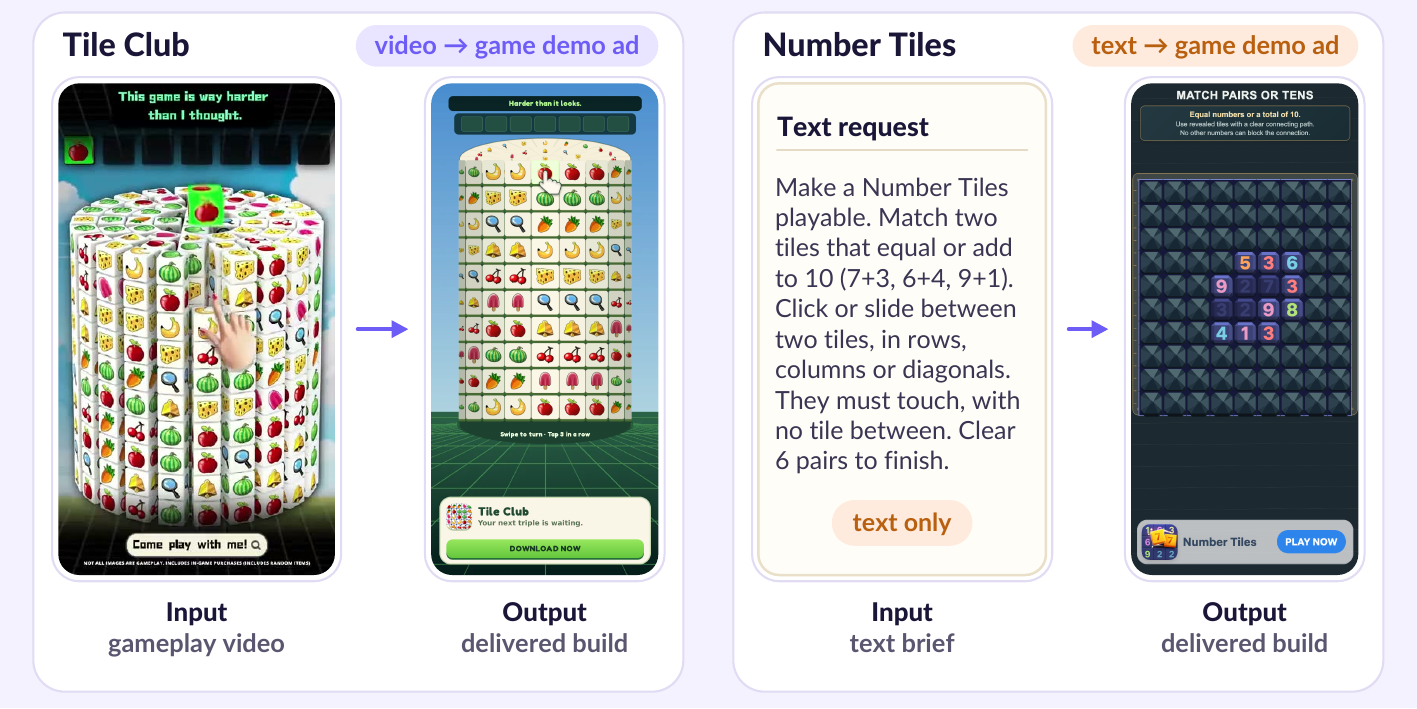}

\Needspace{5\baselineskip}
The two runs below take different inputs:
\begin{itemize}\setlength{\topsep}{2pt}\setlength{\parskip}{0pt}\setlength{\itemsep}{1pt}\setlength{\leftmargin}{1.4em}
\item \textbf{Tile Club tower.} The input on the left is a recorded gameplay video of Tile Club, with the tower on screen and its moves shown as they play. Input understanding reads the rules to reproduce from it (a swipe turns the tower, a tap draws a tile) and records the board, tiles and interface of the game as creative dimensions. The build on the right renders them as a ring tower over a seven-slot tray, where three matching tiles in a row clear the board. In a recorded offline run the delivered file plays from its first screen to the finish page. A drag turns the tower, nine taps pick apple tiles, and three clears raise the score from 1 to 3. Every rule, asset and check comes from the agent's own reading of the input.
\item \textbf{Number Tiles.} The run starts from a text brief alone. The brief asks for matching two tiles that equal or add to 10, clicking or sliding between two touching tiles, to clear six pairs of tiles. It gives these rules without a picture or any example screen, so the board, the tile faces and the layout that a video would have shown must be designed from the text as well as the rules. The request card on the left carries the opening rules. The build on the right turns them into a screen with a rule card above a faceted board of face-down tiles and a cluster of revealed number tiles on it.
\end{itemize}
\par
\Needspace{3\baselineskip}\subsubsection{Derivation route}\label{b:4.10}In the derivation route, the input is a delivered game demo ad and one declared change. The gameplay is kept, and only the dimensions the change names are redesigned. Figure~\ref{fig:10} shows two derivations.

\plate{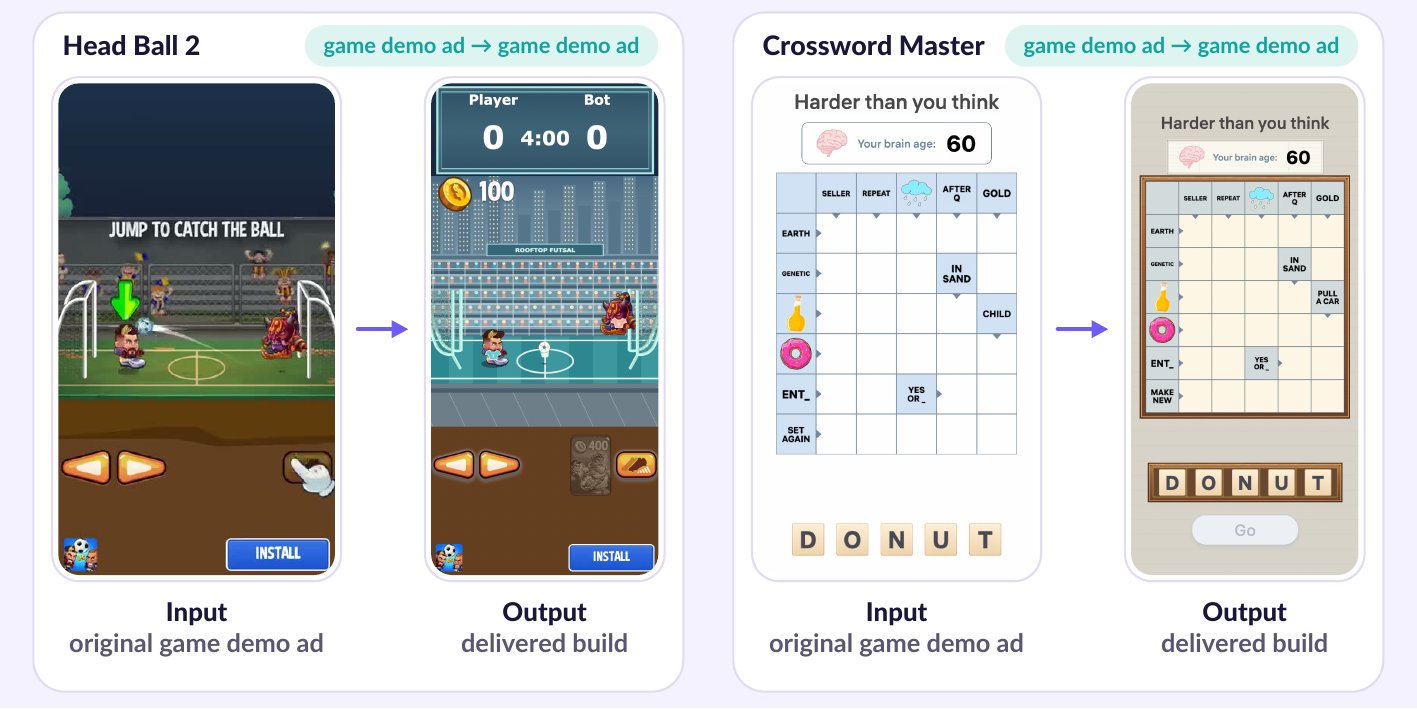}

The two derivations below apply different declared changes:
\begin{itemize}\setlength{\topsep}{2pt}\setlength{\parskip}{0pt}\setlength{\itemsep}{1pt}\setlength{\leftmargin}{1.4em}
\item \textbf{Head Ball 2.} The left frame is a recorded clip of the original ad: a grass pitch with two players, two goals, a jump-to-catch prompt and an install button. Input understanding reads the original page and its code, so the jump-to-catch and kick controls, the two players and the goals are kept as a frozen core, and creative planning opens only the visual dimensions the change names. The build on the right redraws the pitch as a rooftop futsal court under a city skyline, with stands, a scoreboard and timer and a coin counter. Its recorded clip shows the opening play. A tap on the JUMP prompt scores, the GOAL! banner and confetti fire, the coin counter rises from 0 to 100, and the 4:00 match starts.
\item \textbf{Crossword Master.} The left frame is the original ad: a crossword board on a white page, with the tutorial word at the bottom. The board layout, clue cells, tutorial word and word-entry gameplay are kept, and the declared change is the look of the page. The build on the right turns the white page into a wooden letterpress frame on warm newsprint, with the tutorial word set in a wooden letter tray. Recorded clips of both builds play the same move. Dragging the letters of DONUT into its row and pressing Go takes the brain age from 60 to 55 in each build.
\end{itemize}
\par
\Needspace{3\baselineskip}\subsubsection{Product interactive route}\label{b:4.11}In the product interactive route, a few supplied product assets and one action make an ad that reveals a single selling point. Creative planning fixes a three-part core (the input prompt, the benefit or offer to reveal, and the CTA destination) and opens the dimensions the request leaves free. Each delivered file maps one action to one selling point and one call to action in a standalone HTML file with no external dependencies. Figure~\ref{fig:12} shows two examples from the assets on the left to the delivered file on the right.

\plate{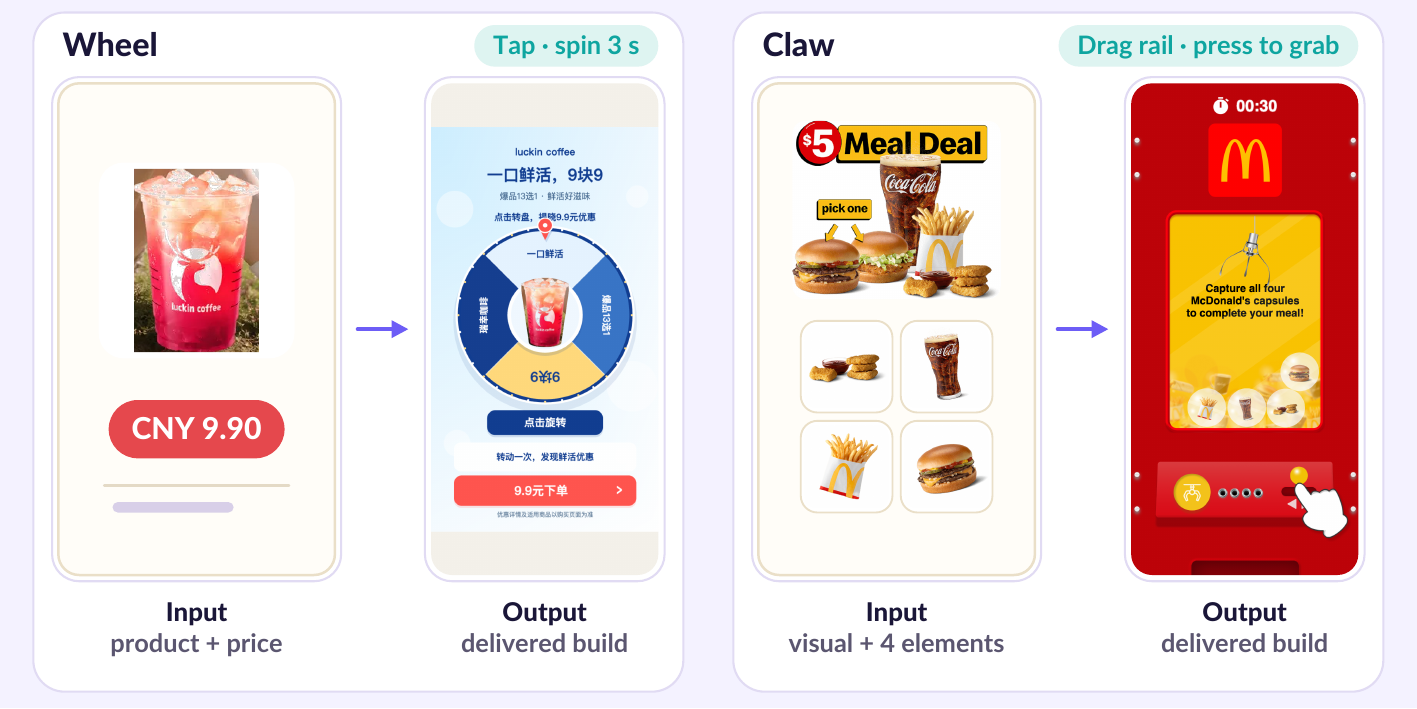}

\Needspace{5\baselineskip}
The two examples below use different supplied assets:
\begin{itemize}\setlength{\topsep}{2pt}\setlength{\parskip}{0pt}\setlength{\itemsep}{1pt}\setlength{\leftmargin}{1.4em}
\item \textbf{Wheel.} The left frame shows the supplied product image and one price line, CNY 9.90. The build on the right sets the four sectors around the product image, with the prompt above asking for a tap and a call-to-action button below the wheel. A tap spins the sectors and stops the offer sector under the pointer after \code{spin_duration_ms}, set here to 3,000\,ms in this build.
\item \textbf{New Claw.} The left frame shows a brand visual and four product elements. In Playable Factory's New Claw Version 7, the build on the right turns them into a claw machine, with the four elements on food badges below the claw and a 30-second timer at the top. The player drags the claw along its rail and presses to grab, and catching all four completes the meal that the call to action offers.
\end{itemize}
\par
\section{Conclusion}\label{sec:5}
\par\phantomsection\label{b:6}
AdMuse Playable is an agent that turns text, a video, a URL link or an existing playable ad into a deliverable interactive ad. In one pass it goes through five stages: input understanding, creative planning, asset generation, iterative quality assurance, and platform adaptation. Across these stages, it turns the accepted input into a structured understanding of the gameplay or selling points, fixes the interaction form, the six creative dimensions and a code skeleton in a creative plan, generates and checks each asset class and assembles them into a build, checks the build against the plan and returns each failed check to its owner for repair and retest, and repackages the accepted HTML for the target platform.

Across the experiments, this agent produced usable creatives more often than the two general agents and manual production. In time and cost, compared with manual production, one pass of the agent reduced both the average time per creative and the cost per usable creative. In eight live ad accounts over seven days, the delivered playable ads drew more clicks than the other playable ads in the same accounts. At 14.8\,\% of the creatives they took 24.4\,\% of the clicks, and their CTR was 67.6\,\% against 28.9\,\%.\par
\clearpage
\phantomsection\clearpage
\beginappendix
\setcounter{table}{0}\renewcommand{\thetable}{A-\arabic{table}}\renewcommand{\theHtable}{A.\arabic{table}}
\section{Measurement and Reproduction}\label{sec:A}
\Needspace{4\baselineskip}\subsection{Experimental protocol and variant configuration}\label{b:A.3}
The production experiments of Section~\ref{sec:4} use one test set of 40 test items. The set is selected from the platform's real production and live delivery records. Its rules are fixed before any variant runs. An input card fixes the input form defined in Section~\ref{b:3.2} (text, a video, a URL link or HTML), the input content and the target locale. The budget is one generation pass and at most two automatic repairs, with no manual repair. The same card, input and budget go to every variant. Each variant runs each test item once, with prompts, tools, sandbox, temperature, tool timeout and retry limit held fixed across the model-based variants, so that any difference between these variants reflects the design of the production process rather than its configuration. AdMuse Playable runs its five stages once. A failed check returns the work to the stage that owns the defect, and this automatic self-repair stays within the single pass. No manual repair follows the run. The general agents (GPT-6.1-Sol and DeepSeek-V4.1-Flash) work from the same card, tools and budget on the Tencent Muse platform. Manual production is one designer with more than 10 years of experience in interactive ads, working alone from the same card on the same 40 test items, without access to any variant's output. The four ablation variants of Table~\ref{tab:5} run on the same 40 test items and budget, each removing one whole stage from the full AdMuse Playable (DeepSeek-V4.1-Flash).

Assessment is separate from production. The returned creative is passed to two reviewers with its production record set aside. An internal gate or a repair round is a record of the process and does not count as external acceptance. Reviewers run the applicable checks and rate the five dimensions independently and blind to the variant. A third reviewer settles a rating that differs by more than one level. A creative counts as a pass only when it clears all five hard gates of Section~\ref{b:4.3} for the file returned by the single run. A check without execution evidence fails acceptance rather than counting as passed or as not applicable. Results are reported after a single run, not after an open-ended series of corrections.
\par
\Needspace{4\baselineskip}\subsection{Scoring anchors and reviewer procedure}\label{b:A.4}
Table~\ref{tab:3} is the scoring instrument. It defines five dimensions and five anchored levels.

Each level names an observable state of the creative. Level 1 fails, level 2 needs major repair, level 3 is partly met, level 4 needs a minor repair and level 5 meets the request. Anchors are absolute. A creative is placed against the level description, not against the other creatives of the round. The same descriptions serve every variant and both reviewers. Five levels were chosen because discriminating power and validity are lower with two to four categories while reliability plateaus beyond about seven~\cite{preston2000optimal}, and because each point can then carry a verbal anchor, as recommended for ratings compared across raters and studies~\cite{vanderlee2019best}. Dimension names and anchors are held in a standing evaluation sheet completed for every creative, so that reviewers share definitions rather than words~\cite{howcroft2020twenty}. Scores are given for behaviour that the reviewer can observe. The five hard gates of Section~\ref{b:4.3} are checked alongside the ratings on the same dimensions: a build that fails any gate, for example by blocking a legal alternative action, denying the host exit or playing sound before the first touch, fails the run whatever scores the reviewers assign to the build on the five dimensions.

\tabstart{3}{Scoring rubric. Two reviewers rate every creative blind to its variant on these five dimensions (1--5); a difference of more than one level on a dimension is settled by a third reviewer (Appendix~\ref{b:A.4}).}
\panelname{Five-level anchored scores (1--5), applied by two independent reviewers}
{\footnotesize
\begin{tabularx}{\linewidth}{@{}P{.176\linewidth}YYYYY@{}}
\toprule
\textbf{Dimension} & \textbf{1 Fails} & \textbf{2 Major repair} & \textbf{3 Partly met} & \textbf{4 Minor repair} & \textbf{5 Meets the request}\\
\midrule
Gameplay or claim fidelity & Rule or claim absent or contradicted & Core rule or claim wrong & A rule branch or claim missing & Edge case mishandled & Rule and claims match the source\\ 
Playability and completion & No playable path & Play stops before the outcome & Outcome needs an unintended shortcut & Outcome reached; flawed end state & Intended path reaches its outcome\\ 
Asset fit & Assets obscure the task & Assets contradict task or style & Some cues conflict & Cues fit; one asset strays & Art and cues support the action\\ 
Specification and compatibility & File fails on the target & Load, size or link fails & A format or layout issue remains & Checks pass; flawed metadata & Target checks pass\\ 
Guidance and copy & No prompt, or prompts name other actions & A main prompt misnames its action & A hint or locale is missing & Copy fits; one hint is weak & Prompts fit the action and locale\\ 
\bottomrule
\end{tabularx}}
\tabend

Each creative is scored independently by two reviewers blind to its variant, and a third reviewer settles a difference of more than one level on a dimension, as Section~\ref{b:4.3} describes in detail. Reviewers do not see the variant, the production record or the other reviewer's rating sheet. The creatives that open the evaluation round serve as practice and remain outside the main comparison.

Failures in the ablations are coded into the four families of Table~\ref{tab:5}, one family per stage: understanding, planning, assets and QA. Each variant removes one stage, so every failed test item is coded in that stage's family. Differences from AdMuse Playable are therefore attributable to the stage removed.
\par
\Needspace{4\baselineskip}\subsection{Time and cost accounting}\label{b:A.6}
Time is the elapsed duration of one creative. For AdMuse Playable, time is the sum of the five stage timings, and the variants are paired within each test item. Manual production is reported in working hours and converted to hours per test item on a fixed weekly-hours basis recorded with the calculation. The conversion includes review and rework, and the parameters and calculation script are retained. Each variant is timed independently, and no stage time is transferred from one variant to another, so the time and cost columns can be compared row by row across the five variants in the table.

All variants are priced on the common basis of Table~\ref{tab:A6}: labour at the hourly rate, model and tool calls at unit prices for tokens, renders and checks, licensing and capacity for music and media, and rework amortised per retest item. Unit prices are public list prices and hourly rates are taken from quoted ranges. Platform media spend belongs to the online results of Appendix~\ref{b:A.7}. A cost is charged to the variant that incurred it, so the agent's own self-repair is included in its cost and manual production includes its review and rework.

\tabstart{A6}{Cost components (USD per test item). Common cost basis: hourly labour, model and tool calls at list prices, licensing and capacity, and rework per retest item (Appendix~\ref{b:A.6}).}
\begin{tabularx}{\linewidth}{@{}YQ{.110\linewidth}Q{.130\linewidth}Q{.135\linewidth}Q{.085\linewidth}Q{.070\linewidth}@{}}
\toprule
\textbf{Variant} & \rh{Labour} & \rh{Model and\\tool calls} & \rh{Licensing and\\capacity} & \rh{Rework} & \rh{Total}\\
\midrule
Manual production & 74.00 & 0.00 & 2.20 & 9.80 & 86.00 \\
DeepSeek-V4.1-Flash (general agent) & 2.40 & 2.40 & 0.40 & 0.80 & 6.00 \\
GPT-6.1-Sol (general agent) & 2.40 & 5.20 & 0.60 & 0.80 & 9.00 \\
AdMuse Playable (DeepSeek-V4.1-Flash) & 1.20 & 2.20 & 0.50 & 0.60 & 4.50 \\
AdMuse Playable (GPT-6.1-Sol) & 1.00 & 3.40 & 0.70 & 0.50 & 5.60 \\
\bottomrule
\end{tabularx}
\tabend

Two unit figures are built from these components. Cost per test item is the mean production cost over the 40 test items. Cost per usable creative is that figure divided by the variant's pass rate.
\par
\Needspace{4\baselineskip}\subsection{Online archive basis}\label{b:A.7}
The online table reports live delivery results. The source is the live-delivery dashboard of the eight playable-ad accounts the team runs, covering the most recent seven days. A row of the export is one playable creative asset in one account. The pool is all playable rows in these accounts, and each group's share of creatives, spend, impressions and clicks is its part of the pooled sum, so the shares of the two groups sum to 100\,\% in each column. Creatives delivered by AdMuse Playable form the first group. All other playable ads form the comparison group. CTR is clicks over impressions. It is a rate, not a share, so the two rows do not sum to 100\,\% and are compared directly with each other in the table.
\par
\end{document}